\documentclass{article}

\usepackage{microtype}
\usepackage{graphicx}
\usepackage{subcaption}
\usepackage{booktabs} 
\usepackage{multirow}
\usepackage{wrapfig} 

\usepackage{hyperref}

\usepackage[preprint]{icml2027}

\usepackage{amsmath}
\usepackage{amssymb}
\usepackage{mathtools}
\usepackage{amsthm}

\usepackage[capitalize]{cleveref}
\crefname{figure}{Fig.}{Figs.}
\crefname{table}{Tab.}{Tabs.}
\crefname{equation}{Eq.}{Eqs.}
\crefname{section}{Sec.}{Secs.}
\crefname{subsection}{Sec.}{Secs.}
\crefname{appendix}{App.}{Apps.}

\theoremstyle{plain}

\theoremstyle{definition}

\theoremstyle{remark}

\usepackage[textsize=tiny]{todonotes}

\icmltitlerunning{Monotone Camera Response Calibration for HDR 3D Reconstruction}

\begin{document}

\twocolumn[
  \icmltitle{Monotone Camera Response Calibration for HDR 3D Reconstruction}



  \icmlsetsymbol{equal}{*}

  \begin{icmlauthorlist}
    \icmlauthor{Kaixuan Zhang}{yyy,sch}
    \icmlauthor{Minxian Li}{yyy}
    \icmlauthor{Mingwu Ren}{yyy}
    \icmlauthor{Xiatian Zhu}{sch}
  \end{icmlauthorlist}

  \icmlaffiliation{yyy}{Nanjing University of Science and Technology, Nanjing, China}
  \icmlaffiliation{sch}{University of Surrey, Surrey, United Kingdom}

  \icmlcorrespondingauthor{Minxian Li}{minxianli@njust.edu.cn}

  \icmlkeywords{Machine Learning, ICML}

  \vskip 0.3in
]



\printAffiliationsAndNotice{}  

\begin{abstract}
In high dynamic range (HDR) 3D reconstruction, the camera response function (CRF) plays a central role in mapping exposure-scaled scene radiance to low dynamic range (LDR) pixel intensities. However, an inaccurate CRF can compensate for errors in the estimated HDR radiance, yielding high-quality LDR novel views despite physically inaccurate radiance recovery. Despite this ambiguity, little attention has been paid to how CRF modeling affects HDR radiance recovery. Existing methods typically parameterize CRFs using neural networks (\textit{e.g.}, MLPs) without explicitly enforcing monotonicity. Some even apply the CRF before radiance compositing, violating the physical image formation process. 
We therefore propose \textbf{CalCRF}, which guarantees monotonicity by modeling each channel's log-slope with a spline and jointly calibrates white balance and exposure and apply it to each pixel after compositing.
To our knowledge, this paper is the first systematic study of how CRF parameterization and placement affect HDR radiance recovery across various scene representations.
Our controlled $3\times4$ study evaluates three CRFs (including CalCRF) on four backbones, both before and after compositing where CalCRF achieves the best HDR recovery on every backbone.
Source code will be publicly released.
\end{abstract}

\section{Introduction}
\label{sec:intro}
In high dynamic range (HDR) 3D reconstruction, we aim to recover scene radiance from low dynamic range (LDR) photographs taken at multiple viewpoints and exposures~\citep{hdrnerf,hdr-plenoxels}.
Each pixel records the result of a nonlinear camera response function (CRF) that maps exposure to intensity~\citep{debevec1997}.
When we estimate the scene and the CRF jointly, an error in the radiance can be offset by a change in the response.
A model can therefore reproduce the photographs accurately even when it recovers the wrong scene colors or contrast.

\begin{figure}[tbp]
    \centering
    \includegraphics[width=\linewidth]{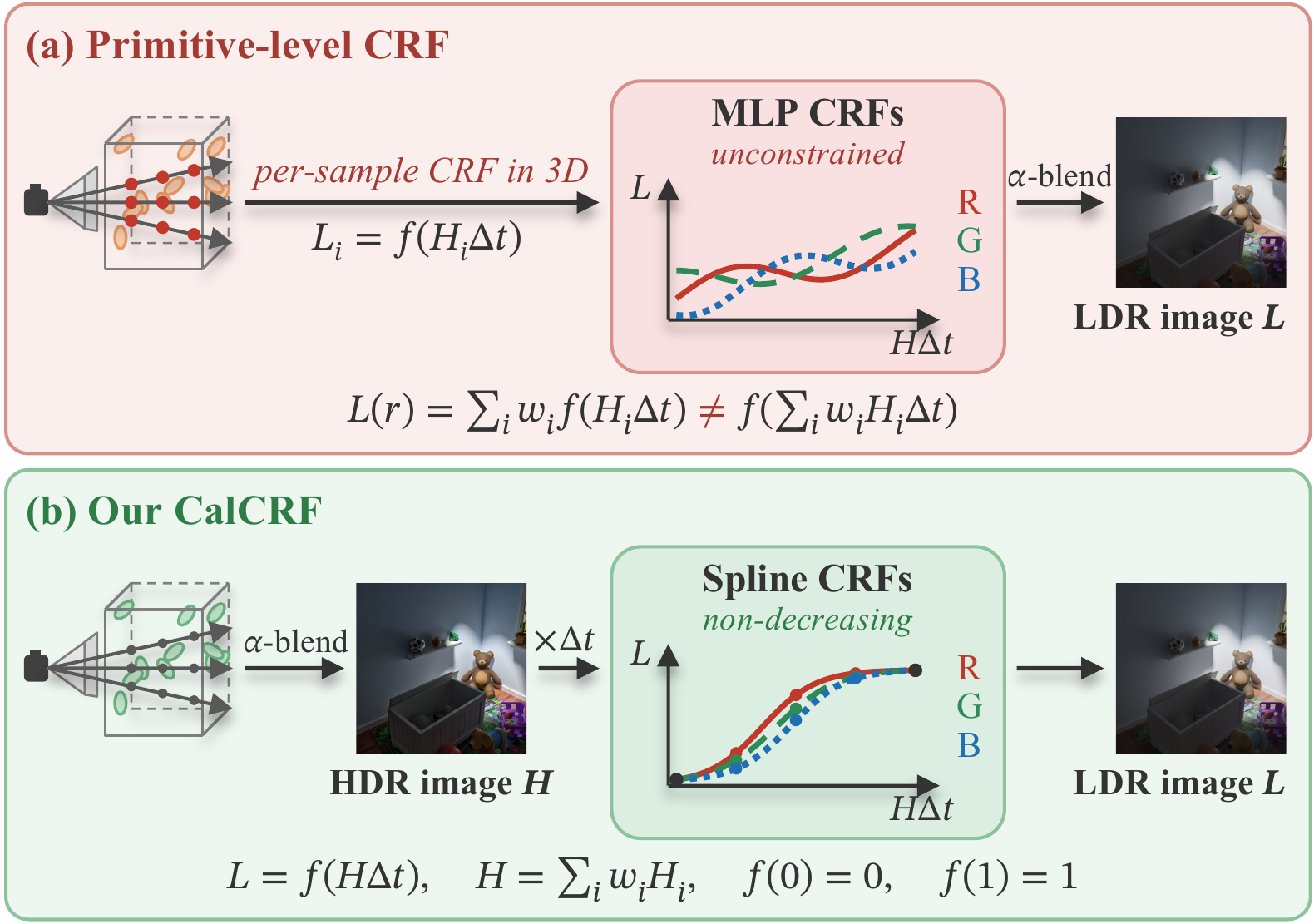}
    \caption{\textbf{Different placements of CRF.}
    (a) Applying a nonlinear CRF before $\alpha$-blending can yield different pixel intensities for the same composited radiance.
    (b) CalCRF first composites radiance into an HDR image, then applies exposure and a monotone CRF to each pixel.}
    \label{fig:crf_motivation}
    \vspace{-1em}
\end{figure}

Two design choices affect how the CRF constrains the recovered radiance.
The first is \emph{where to apply the response}.
HDR-NeRF~\citep{hdrnerf} maps the radiance of each volume sample, scaled by the exposure time, to an LDR color, and HDR-GS~\citep{hdr-gs} does the same for each Gaussian primitive.
Both then blend these colors to form a pixel.
A camera, however, responds to the total light reaching that pixel~\citep{debevec1997}.
Because the response is nonlinear, blending colors after tone mapping generally differs from tone mapping the accumulated radiance (\cref{fig:crf_motivation}(a)).
Consequently, the predicted pixel value can depend on how the scene representation distributes radiance among overlapping primitives.

The second choice is \emph{how to constrain the response}.
For a fixed camera setting, increasing the incident light should never decrease the recorded intensity.
The per-channel multilayer perceptrons (MLPs) in HDR-NeRF \citep{hdrnerf} and HDR-GS \citep{hdr-gs} provide no such guarantee, and their weights offer little insight into how sensitivity varies with exposure.
GaussHDR~\citep{gausshdr} augments a global tone-mapping MLP with a residual MLP conditioned on local features, applying both to individual Gaussians and rendered pixels.
PhysHDR-GS~\citep{physhdrgs} uses one MLP to tone-map exposure-scaled and relit HDR images and another to fuse the LDR predictions.
In both cases, the same exposure can yield different intensities depending on local features or the contribution of each branch.
This makes it difficult to separate the camera response from scene-dependent corrections.

An explicit curve makes these constraints easier to examine.
HDR-Plenoxels~\citep{hdr-plenoxels} applies a piecewise linear curve after compositing, but its smoothness penalty still permits negative slopes.
Even a monotone curve leaves the relative scales of the color channels ambiguous.
For example, doubling the red radiance and shifting the red response by one stop toward higher exposures preserves every LDR observation~\citep{debevec1997} while giving the HDR reconstruction a red cast that no global rescaling can remove.
Errors in nominal exposure times can further distort the learned response.

How much does the choice of CRF matter for HDR 3D reconstruction?
Comparisons of complete systems often vary the scene representation and the CRF together.
We compare three responses on each of four representations under a common protocol ($4\times3$).
The backbones are neural radiance fields (NeRF~\citep{nerf}), voxel grids (Plenoxels~\citep{plenoxels}), Gaussian splatting (3DGS~\citep{3dgs}), and triangle splatting (2DTS~\citep{2dts}).
On each backbone, we test the MLP of HDR-NeRF, the piecewise linear CRF of HDR-Plenoxels, and our proposed \textbf{CalCRF} before and after compositing.
On synthetic scenes with 3DGS, for example, the pixel-level MLP and CalCRF differ by just $0.12$~dB in LDR PSNR at the observed exposures, yet CalCRF achieves $8.66$~dB higher HDR PSNR on the same test views (\cref{tab:exp:syn_psnr}).

CalCRF applies an explicit response to the composited HDR image.
For each color channel, a piecewise linear spline represents the log-slope of the response curve.
Each knot controls how sensitive the camera is to a change in log exposure near that knot.
Integrating the exponentiated spline guarantees monotonicity, while a curvature penalty encourages smooth changes in sensitivity.
We fix the relative channel scales by requiring all three curves to reach half intensity at the same exposure.
We also learn exposure offsets for individual settings and shots, excluding any global shift or linear trend in log exposure that could be absorbed into the radiance and response curve.

In summary, our \textbf{contributions} are threefold.
\textbf{First}, we are the first to analyze how CRF placement, curve shape, and calibration affect radiance recovery and explain why accurate LDR predictions alone cannot establish the accuracy of either the CRF or the reconstructed scene in HDR 3D reconstruction.
\textbf{Second}, we introduce CalCRF, a monotone response model that makes each channel's sensitivity explicit and jointly calibrates white balance and exposure without changing the 3D representation.
\textbf{Third}, we compare the learned curves with known responses and evaluate the reconstructed scenes through novel view synthesis where CalCRF achieves the best HDR performance on all backbones in our controlled comparison.

\section{Related Work}
\label{sec:related}

\begin{figure*}[t]
    \centering
    \includegraphics[width=\linewidth]{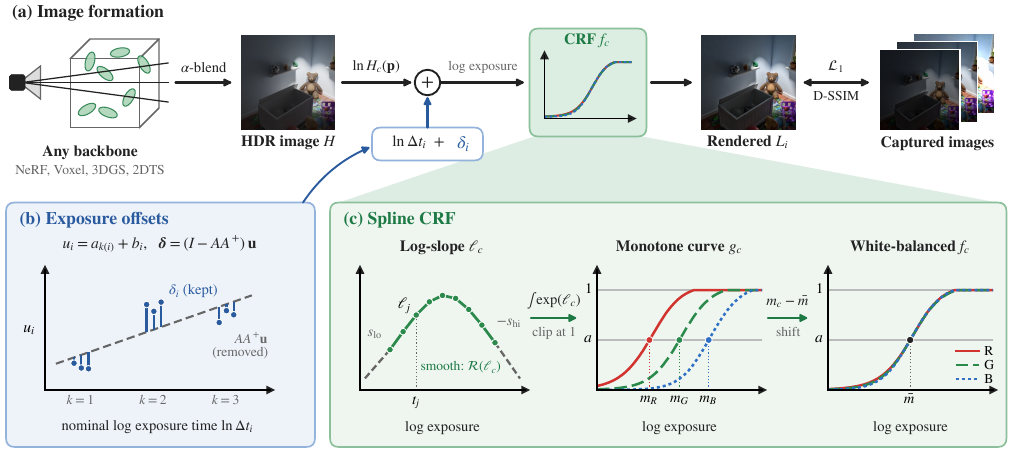}
    \caption{\textbf{Overview of CalCRF.}
    (a) Any backbone composites radiance into an HDR image $H$. The nominal log exposure time and a learned offset $\delta_i$ are added to $\ln H$, and a per-channel CRF maps every pixel to its LDR value (\cref{eq:formation}).
    (b) The offsets combine a per-setting error $a_k$ and a per-shot error $b_i$. We remove their constant and linear trend in $\ln\Delta t_i$, which the radiance and the CRF could absorb, and keep the residual (\cref{eq:offset}).
    (c) A piecewise linear spline with a curvature penalty models the log-slope $\ell_c$. Integrating its exponential gives a curve $g_c$ that is monotone for any parameter values and can saturate at a finite exposure (\cref{eq:method:our_crf}). Shifting the three curves to reach the level $a$ at the same log exposure $\bar m$ fixes the white balance (\cref{eq:wb}).}
    \label{fig:method}
\end{figure*}

\textbf{Classical radiometric calibration} estimates the camera response and scene radiance from photographs taken at different exposures, typically from a fixed viewpoint.
\citet{debevec1997} recovers a smooth inverse response from aligned photographs with known exposure times, determining radiance up to a global scale.
When exposure ratios are also unknown, different combinations of response curves and exposure ratios can explain the same observations~\citep{grossberg2003determining}.
EMoR~\citep{grossberg2004modeling} constrains the shape of the CRF using a low-dimensional basis learned from a collection of response curves.
In multi-view reconstruction, the radiance at each pixel depends on the viewpoint and the shared 3D scene.
CalCRF learns the scene and the response curves jointly, using nominal exposure times to constrain exposure corrections.

\textbf{Camera responses in HDR 3D reconstruction.}
Methods developed for HDR novel view synthesis illustrate how the choice of response model couples the camera to the 3D representation.
HDR-NeRF~\citep{hdrnerf} and HDR-GS~\citep{hdr-gs} apply per-channel MLPs to volume samples and Gaussians, respectively.
GaussHDR~\citep{gausshdr} shares a global MLP and a local residual MLP across primitive-level and image-level tone mapping.
PhysHDR-GS~\citep{physhdrgs} uses separate MLPs for tone mapping and fusion of its two branches.
HDR-Plenoxels~\citep{hdr-plenoxels} applies white balance and an explicit piecewise linear CRF to a rendered HDR image, but its smoothness penalty does not ensure monotonicity.
CalCRF models the response at the pixel level with a monotone curve and regularizes its log-slope.
We study each response model across multiple representations to isolate its effect on radiance recovery.

\section{Method}
\label{sec:method}

\subsection{Camera Response Functions}
\label{sec:methods:pre_crf}

We approximate the camera's imaging pipeline, including white balance and tone mapping, with a global response function $f$ for each color channel~\citep{hdrnerf,hdr-gs}.
For a single pixel and channel (\cref{fig:crf_motivation}(b)), the recorded LDR intensity is
\begin{equation}
\label{eq:crf}
    L = f(H \Delta t),
\end{equation}
where $H$ is the irradiance at the sensor and $\Delta t$ is the exposure time.
When exposure is normalized by the saturation exposure, the ideal response maps darkness to zero and saturation to one, $f(0)=0$ and $f(1)=1$.
It is nondecreasing, so $f(x_1)\leq f(x_2)$ whenever $x_1<x_2$.
The response acts on the total exposure at each pixel on the image plane~\citep{crfs}.

\subsection{Overview}
\label{sec:method:overview}
Given multi-view LDR photographs with known camera poses and nominal exposure times, we jointly estimate a 3D representation of scene radiance, the camera response, and exposure corrections.
CalCRF operates on the HDR image rendered by the backbone (\cref{fig:method}).
The same scene can thus be rendered from a new viewpoint in HDR or mapped to LDR at a chosen exposure.

\textbf{Image formation.}
For each color channel $c\in\{R,G,B\}$, the backbone composites radiance at pixel $\mathbf{p}$ as
\begin{equation}
    H_c(\mathbf{p}) = \textstyle\sum_{n} w_n(\mathbf{p})\, r_{n,c},
    \label{eq:composite}
\end{equation}
where $r_{n,c}$ is the radiance of the $n$-th volume sample or primitive and $w_n(\mathbf{p})$ is its blending weight.
We use this rendered value as a proxy for sensor irradiance.
For training image $i$, the predicted LDR intensity is
\begin{equation}
    L_c(\mathbf{p}) = f_c\big(\ln H_c(\mathbf{p}) + \ln\Delta t_i + \delta_i\big),
    \label{eq:formation}
\end{equation}
where $\Delta t_i$ is the nominal exposure time, $\delta_i$ is a learned exposure offset, and $f_c$ is the CRF of channel $c$.
Here and below, we express the CRF as a function of log exposure.
At a fixed exposure time and offset, any distribution of radiance among samples or primitives that gives the same $H_c(\mathbf{p})$ yields the same LDR prediction.

\textbf{Constraints on joint recovery.}
Several combinations of radiance, response, and exposure can explain the same photographs.
CalCRF constrains the solution in three ways.
(i) \emph{Curve shape.} Each curve is the integral of an exponentiated log-slope spline, which makes it monotone by construction, and a curvature penalty keeps it smooth between the training exposures (\cref{sec:method:crf}).
(ii) \emph{White balance.} A reparameterization makes all three curves reach the same output level at the same log exposure, which fixes the relative scales of the channels (\cref{sec:method:crf}).
(iii) \emph{Exposure.} The offsets $\delta_i$ correct errors in the nominal exposure times, and a projection removes the components that the radiance and the CRF could absorb (\cref{sec:method:offset}).
The backbone, the curves, and the offsets are optimized jointly from the LDR images alone (\cref{sec:optim}).

\subsection{Explicit Spline-based CRF}
\label{sec:method:crf}

We parameterize the log-slope of the response to guarantee monotonicity while allowing the curve to saturate at a finite exposure.
This avoids prescribing a base curve, such as a gamma function or sigmoid, that could favor a particular synthetic response.
For one channel, we define
\begin{equation}
    f(x) = \min\big(1, F(x)\big),\;\; F(x) = \int_{-\infty}^{x} e^{\ell(s)}\,\mathrm{d}s .
    \label{eq:method:our_crf}
\end{equation}
Since $\exp(\ell)>0$, $F$ is strictly increasing for any $\ell$, and $F(-\infty)=0$, \textit{i.e.}, darkness maps to zero. The log-slope $\ell$ is piecewise linear on $K$ uniformly spaced knots $t_1<\dots<t_K$ with spacing $h$ and learnable values $\ell_1,\dots,\ell_K$.
Outside the knots it continues linearly with learnable slopes $s_{\mathrm{lo}},s_{\mathrm{hi}}>0$: $\ell(s)=\ell_1+s_{\mathrm{lo}}(s-t_1)$ for $s<t_1$, and $\ell(s)=\ell_K-s_{\mathrm{hi}}(s-t_K)$ for $s>t_K$.
The two tails give a power-law dark response and a finite bright asymptote. If the asymptote exceeds $1$, the response clips to $1$ at a learned finite exposure. \cref{sec:app:crf_impl} gives the closed-form evaluation and the gradient used at saturation.

\textbf{Regularization.}
We penalize the curvature of the log-slope,
\begin{equation}
    \mathcal{R}(\ell) = \frac{1}{h^{3}}\sum_{j=2}^{K-1}\big(\ell_{j+1}-2\ell_j+\ell_{j-1}\big)^2 ,
    \label{eq:smooth}
\end{equation}
which approximates the integrated squared curvature of the log-slope. \cref{sec:app:crf_impl} gives the initialization and the zero-penalty cases.

\textbf{Per-channel curves and white balance.}
We learn one curve $g_c$ per channel.
For any $\kappa_c>0$, the pairs $(H_c,g_c)$ and $(\kappa_c H_c,\,g_c(\cdot-\ln\kappa_c))$ yield identical LDR images.
The relative channel scales can therefore drift during training, introducing a color cast in the reconstructed scene.
We align the curves at middle gray by setting
\begin{equation}
    f_c(x) = g_c\big(x + m_c - \bar m\big), \quad \bar m = \tfrac{1}{3}\textstyle\sum_{c} m_c ,
    \label{eq:wb}
\end{equation}
where $g_c(m_c)=a$ and $a=0.5$.
This fixes the two relative channel scales by assuming that all three channels reach half intensity at the same log exposure $\bar m$.
The overall radiance scale remains undetermined (\cref{sec:app:evaluation}).
We describe the solver for $m_c$ in \cref{sec:app:crf_impl}.

\subsection{Learnable Exposure Offsets}
\label{sec:method:offset}
The actual exposure time can differ systematically from the nominal setting and vary from shot to shot.
If left unmodeled, these errors can distort the recovered radiance or the CRF.
We learn a log-exposure offset $\delta_i$ for each training image (\cref{eq:formation}) from a setting error $a_k$ shared across views and a shot-specific error $b_i$,
\begin{equation}
    \boldsymbol{\delta} = Q\,\mathbf{u}, \quad u_i = a_{k(i)} + b_i, \quad Q = I - A A^{+},
    \label{eq:offset}
\end{equation}
where $k(i)$ is the exposure setting of image $i$, $A=[\mathbf{1},\,\ln\boldsymbol{\Delta t}]$ stacks a constant and the nominal log exposure times of all training images, and $A^{+}$ is its pseudo-inverse.
The projection removes the constant and log-exposure components of the offsets, which would otherwise leave the exposure scale and exponent undetermined (\cref{sec:app:offset}).
A ridge prior $\lambda_b b_i^2$ keeps the shot-to-shot errors small.
At test time, we use the mean training offset for each observed exposure setting and the nominal time for each held-out setting.

\subsection{Model Optimization}
\label{sec:optim}
CalCRF applies to any differentiable backbone that renders an HDR image.
It keeps the training loss of the backbone and adds two regularizers, so the loss for training image $i$ is
\begin{equation}
    \mathcal{L} = \mathcal{L}_{\mathrm{backbone}} + \underbrace{\lambda_s\textstyle\sum_{c}\mathcal{R}(\ell_c) + \lambda_b\, b_i^2}_{\mathcal{L}_{\mathrm{CalCRF}}} ,
\label{eq:loss}
\end{equation}
where $\mathcal{L}_{\mathrm{backbone}}$ compares the captured image with the rendered LDR image (\cref{eq:formation}).
The two added terms smooth the response curves (\cref{eq:smooth}) and keep the shot-specific exposure errors small (\cref{eq:offset}).
We optimize from LDR observations alone, with no prescribed CRF or unit-exposure anchor.
\cref{sec:app:implementation} gives the loss of each backbone and the weights.

\begin{table*}[t]
\centering
\caption{Novel-view PSNR (dB) on the synthetic HDR-NeRF scenes. We evaluate HDR reconstruction and LDR rendering at observed (OE) and held-out (NE) exposures. All CRFs use the same nominal exposure times without a unit-exposure anchor. Bold marks the best CRF for each metric in each row.}
\label{tab:exp:syn_psnr}
\resizebox{\textwidth}{!}{
\begin{tabular}{lcccccccccc}
\toprule
\multirow{2.5}{*}{Backbone} & \multirow{2.5}{*}{Placement} & \multicolumn{3}{c}{MLP} & \multicolumn{3}{c}{PWL} & \multicolumn{3}{c}{CalCRF} \\
\cmidrule(lr){3-5} \cmidrule(lr){6-8} \cmidrule(lr){9-11}
& & LDR-OE & LDR-NE & HDR & LDR-OE & LDR-NE & HDR & LDR-OE & LDR-NE & HDR \\
\midrule
\multirow{2}{*}{NeRF \citep{nerf}} & Primitive & \textbf{39.68} & 38.64 & 32.66 & 34.21 & 13.31 & 17.75 & 39.51 & \textbf{38.77} & \textbf{36.18} \\
& Pixel & \textbf{39.20} & \textbf{38.14} & 32.93 & 31.01 & 10.70 & 17.50 & 38.72 & 38.04 & \textbf{37.69} \\
\midrule
\multirow{2}{*}{Voxel \citep{plenoxels}} & Primitive & \textbf{35.16} & 28.14 & 27.77 & 29.37 & 13.81 & 18.03 & 34.89 & \textbf{34.41} & \textbf{33.40} \\
& Pixel & \textbf{35.19} & 30.67 & 29.10 & 25.16 & 15.83 & 20.54 & 34.80 & \textbf{34.06} & \textbf{34.83} \\
\midrule
\multirow{2}{*}{3DGS \citep{3dgs}} & Primitive & 43.13 & 35.21 & 30.26 & 28.98 & 11.20 & 16.05 & \textbf{43.18} & \textbf{42.53} & \textbf{37.59} \\
& Pixel & \textbf{42.24} & 40.61 & 31.20 & 28.00 & 12.16 & 17.54 & 42.12 & \textbf{41.79} & \textbf{39.86} \\
\midrule
\multirow{2}{*}{2DTS \citep{2dts}} & Primitive & 36.84 & 17.68 & 22.10 & 27.80 & 9.49 & 15.33 & \textbf{38.37} & \textbf{37.76} & \textbf{36.35} \\
& Pixel & 38.93 & 34.80 & 30.64 & 26.68 & 10.71 & 17.32 & \textbf{39.30} & \textbf{38.95} & \textbf{38.20} \\
\bottomrule
\end{tabular}}
\end{table*}

\section{Experiments}
\label{sec:exps}

We assess how accurately each model recovers the camera response and scene radiance.
On synthetic scenes, we compare the learned CRFs with the known curves and render HDR images from unseen viewpoints for comparison with ground truth.
On both synthetic and real scenes, we use LDR novel view synthesis to test how well the reconstructed scene and response together predict photographs at different exposures.

\textbf{Data and splits.}
We use the eight synthetic scenes rendered in Blender~\citep{blender} and four real scenes from HDR-NeRF~\citep{hdrnerf}.
Each scene has 35 viewpoints and five exposure settings.
Following GaussHDR~\citep{gausshdr}, we train on 18 views at $\{t_1,t_3,t_5\}$ and evaluate on the remaining 17 views.
LDR-OE measures accuracy at the observed exposures $\{t_1,t_3,t_5\}$.
LDR-NE measures interpolation at the held-out exposures $\{t_2,t_4\}$ on the same test views.
We evaluate extrapolation separately in \cref{sec:app:extrapolation}.

\textbf{Controlled comparison.}
We train NeRF~\citep{nerf}, Voxel~\citep{plenoxels}, 3DGS~\citep{3dgs}, and 2DTS~\citep{2dts} on the same images at the same exposures.
On each backbone, we apply each of three CRFs either to individual samples or primitives before compositing (primitive level) or to the composited image (pixel level).
We compare CalCRF with the per-channel MLP of HDR-NeRF~\citep{hdrnerf} and HDR-GS~\citep{hdr-gs} and the piecewise linear response (PWL) of HDR-Plenoxels~\citep{hdr-plenoxels}.
We train the MLP without the unit-exposure loss and adapt PWL to known exposure times (\cref{sec:app:scale,sec:app:pwl}).
The tone mappers of GaussHDR~\citep{gausshdr} and PhysHDR-GS~\citep{physhdrgs} depend on additional inputs beyond exposure (\cref{eq:crf}).
We compare with the complete GaussHDR system in \cref{sec:app:gausshdr}.

\begin{table}[t]
\centering
\caption{LDR novel-view PSNR (dB) on the real HDR-NeRF scenes at observed (OE) and held-out (NE) exposures. Bold marks the best CRF for each metric in each row.}
\label{tab:exp:real_psnr}
\resizebox{\linewidth}{!}{
\begin{tabular}{lccccccc}
\toprule
\multirow{2.5}{*}{Backbone} & \multirow{2.5}{*}{Placement} & \multicolumn{2}{c}{MLP} & \multicolumn{2}{c}{PWL} & \multicolumn{2}{c}{CalCRF} \\
\cmidrule(lr){3-4} \cmidrule(lr){5-6} \cmidrule(lr){7-8}
& & OE & NE & OE & NE & OE & NE \\
\midrule
\multirow{2}{*}{NeRF} & Primitive & 34.61 & 32.63 & 33.55 & 13.67 & \textbf{34.88} & \textbf{32.90} \\
& Pixel & 33.89 & 32.79 & 31.86 & 20.69 & \textbf{34.64} & \textbf{33.06} \\
\midrule
\multirow{2}{*}{Voxel} & Primitive & 30.19 & 28.88 & 27.06 & 14.86 & \textbf{30.62} & \textbf{29.94} \\
& Pixel & 30.28 & 29.56 & 23.63 & 15.07 & \textbf{30.63} & \textbf{29.95} \\
\midrule
\multirow{2}{*}{3DGS} & Primitive & \textbf{36.22} & 32.83 & 30.11 & 6.16 & 35.98 & \textbf{33.32} \\
& Pixel & 34.65 & 33.65 & 26.64 & 5.94 & \textbf{35.08} & \textbf{33.68} \\
\midrule
\multirow{2}{*}{2DTS} & Primitive & \textbf{35.71} & 31.08 & 27.28 & 5.35 & 35.67 & \textbf{32.57} \\
& Pixel & 34.28 & 33.38 & 26.05 & 7.43 & \textbf{34.89} & \textbf{33.57} \\
\bottomrule
\end{tabular}
}
\end{table}

\subsection{Quantitative Evaluation}
\textbf{Metrics.}
We report PSNR here and SSIM and LPIPS in \cref{sec:app:results}, following \citet{gausshdr}.
Because absolute radiance is undetermined, we align each synthetic HDR view to ground truth with one scale shared across channels before $\mu$-law tone mapping.
For CRF evaluation, we align the log-exposure axis once per synthetic scene and measure curve error in 8-bit code values (\cref{sec:app:evaluation}).

\begin{figure*}[t]
    \centering
    \includegraphics[width=\linewidth]{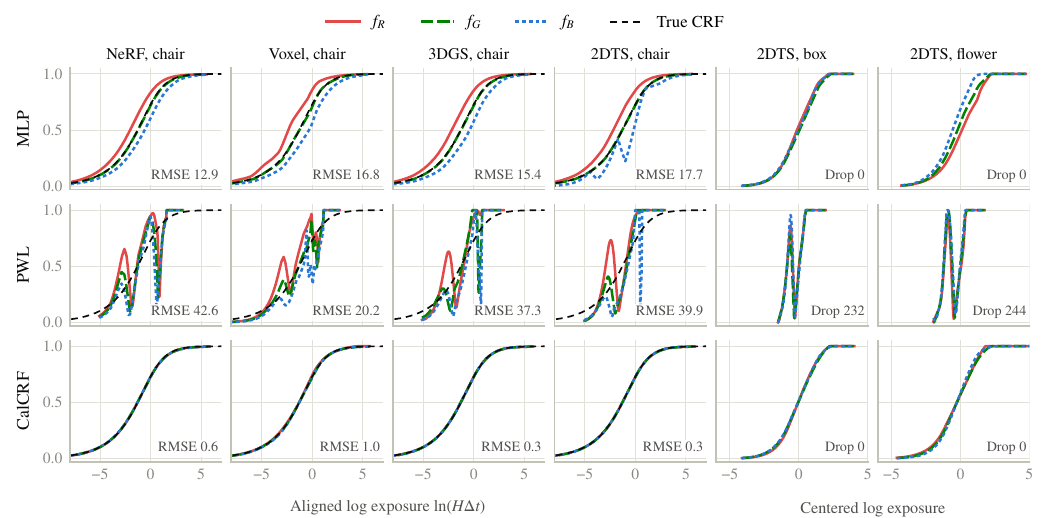}
    \caption{\textbf{Learned response curves of the three CRFs at the pixel level}. The first four columns show one synthetic scene (\textit{chair}) on all four backbones, with one exposure shift per panel, shared by the channels, to align the curves with the true CRF. The last two columns show two real scenes (\textit{box} and \textit{flower}) with 2DTS, centered at the median training exposure. Curves are drawn over the exposure range of the training pixels. RMSE is measured against the true CRF and Drop is the largest decrease of a curve, both in 8-bit code values.}
    \label{fig:exp:crf_compare}
    \vspace{-1em}
\end{figure*}

\textbf{HDR reconstruction.}
CalCRF achieves the highest mean HDR PSNR in all eight combinations of backbone and placement on synthetic scenes (\cref{tab:exp:syn_psnr}).
It improves over the MLP by $3.5$ to $14.3$~dB ($7.2$~dB on average) and over PWL by more than $14$~dB.
The advantage over the MLP holds for all three seeds tested with pixel-level 3DGS and 2DTS (\cref{sec:app:seeds}).
To measure how much of the gap reflects a color cast, we also give the MLP a separate ground-truth scale for each channel.
CalCRF with a single scale still leads by $2.5$~dB on average.
It gains $1.2$ to $13.1$~dB in five settings, matches the MLP on pixel-level 3DGS, and trails by up to $0.7$~dB on NeRF.
The choice of radiance scale matters particularly for NeRF.
The original HDR-NeRF uses a unit-exposure loss with a target of $0.73$ on synthetic scenes, matching the true response.
It reaches $38.07$~dB, compared with $37.69$~dB for pixel-level CalCRF (\cref{sec:app:baselines}).
With a target of $0.5$, the MLP reaches $37.96$~dB on NeRF, but the loss reduces synthetic LDR-NE by at least $5.7$~dB on the other backbones (\cref{sec:app:scale}).
A monotone MLP with our calibration comes close to CalCRF on HDR. Its LDR-NE is $0.3$ to $0.4$~dB higher on real scenes and $1.3$ to $1.7$~dB lower on synthetic scenes (\cref{sec:app:strong}).

\textbf{Recovery of the camera response.}
We compare the learned curves directly with the synthetic ground truth (\cref{fig:exp:crf_compare}).
Across backbones and synthetic scenes, the pixel-level root mean squared error (RMSE) is at most $1.7$ code values for CalCRF and ranges from $0.6$ (3DGS, \textit{bear}) to $17.7$ (2DTS, \textit{chair}) for the MLP.
On \textit{chair}, the MLP curves are smooth but shifted across channels on NeRF and 3DGS. On 2DTS, the blue curve also folds.
Both PWL and the MLP can decrease by more than one code value within the training range.
CalCRF is monotone by construction.
With 2DTS, the RMSE of CalCRF stays below $0.5$ code values even on \textit{bathroom}, the synthetic scene with the largest error, and the learned exposure offsets on \textit{box} and \textit{flower} stay below $0.15$ stops (\cref{sec:app:crf_accuracy}).

\textbf{Effect of CRF placement.}
Applying CalCRF after compositing improves synthetic HDR PSNR by $1.4$ to $2.3$~dB on every backbone.
The effect on synthetic LDR-NE varies, with losses of $0.4$ to $0.7$~dB on NeRF, Voxel, and 3DGS and a gain of $1.2$~dB on 2DTS.
For the MLP, the HDR gain is $0.3$~dB on NeRF, $0.9$ to $1.3$~dB on 3DGS and Voxel, and $8.5$~dB on 2DTS.
On real scenes with NeRF, both responses exhibit local false colors in the HDR images at the primitive level that disappear at the pixel level (\cref{fig:app:qual_hdr}).

\textbf{Novel views at observed exposures.}
CalCRF and the MLP predict LDR images of similar quality at observed exposures but CalCRF achieves better HDR accuracy.
The largest deficit is on NeRF, where even the true CRF does not improve the LDR-OE of the MLP (\cref{sec:app:nerf}).
On 3DGS and 2DTS, pixel-level CalCRF is within $0.3$~dB of the true CRF without knowing the response or its scale (\cref{sec:exp:truecrf}).

\textbf{Novel views at held-out exposures.}
On synthetic scenes, CalCRF improves LDR-NE over the MLP by $1.2$ to $20.1$~dB on Voxel~\citep{plenoxels}, 3DGS~\citep{3dgs}, and 2DTS~\citep{2dts}, and performs similarly on NeRF~\citep{nerf}.
On real scenes, it matches or exceeds the MLP in every setting, with gains up to $1.5$~dB (\cref{tab:exp:real_psnr}).
On synthetic scenes, HDR-Plenoxels~\citep{hdr-plenoxels} and HDR-GS~\citep{hdr-gs} trained without HDR supervision trail CalCRF on the corresponding backbone by more than $12$~dB in LDR-NE (\cref{sec:app:baselines}).
On 3DGS, a Softplus MLP closes the synthetic LDR-NE gap, but its HDR PSNR remains at least $7$~dB lower (\cref{sec:app:softplus}).

\subsection{Qualitative Evaluation}
\label{sec:exp:qualitative}

\begin{figure*}[t]
    \centering
    \includegraphics[width=\linewidth]{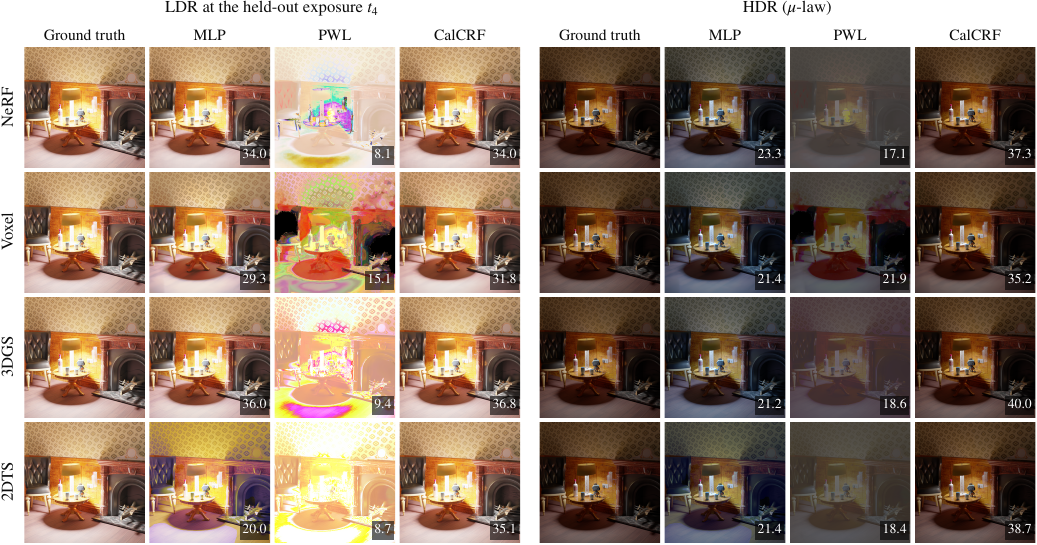}
    \caption{\textbf{Three CRFs on four backbones} (\textit{chair}, pixel level). Left: LDR rendering at the held-out exposure $t_4$. Right: HDR image tone-mapped with the $\mu$-law. Numbers are the PSNR of the image shown. The corresponding curves are in \cref{fig:exp:crf_compare}.}
    \label{fig:exp:qual_backbones}
\end{figure*}

\begin{figure*}[t]
    \centering
    \includegraphics[width=\linewidth]{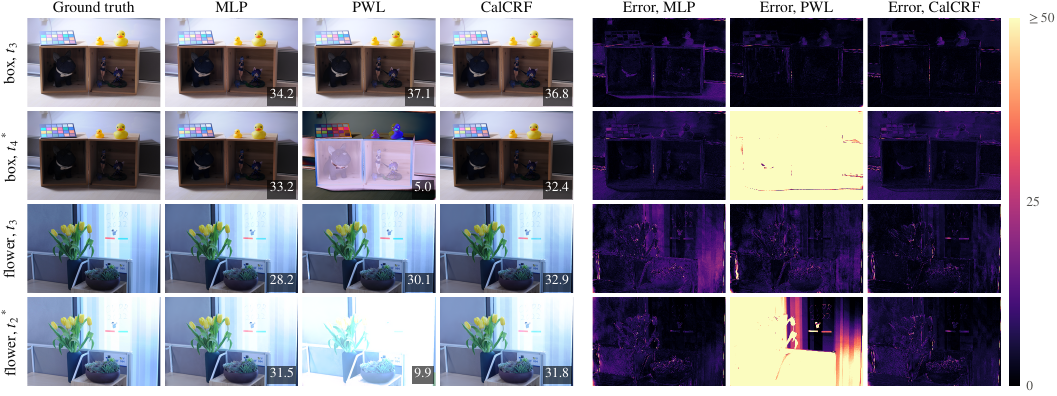}
    \caption{\textbf{Observed and held-out exposures of the same view} (real scenes, 2DTS, pixel level). Exposure $t_3$ is used for training; $^*$ marks held-out exposures. Error maps show the absolute error averaged over the channels in 8-bit code values, and numbers are the PSNR of the image shown.}
    \label{fig:exp:qual_exposure}
\end{figure*}

\cref{fig:exp:crf_compare} shows the learned curves of the three CRFs on four backbones for three scenes.
\cref{fig:app:qual_all} shows all scenes.

\textbf{Across backbones.}
In \cref{fig:exp:qual_backbones}, CalCRF renders the held-out exposure and the HDR image without strong color shifts on all four backbones.
With the MLP, the LDR image is close to that of CalCRF on NeRF \citep{nerf} and 3DGS \citep{3dgs}, less accurate with Voxel \citep{plenoxels}, and shows strong false colors with 2DTS \citep{2dts}, where the blue curve in \cref{fig:exp:crf_compare} folds.
Its HDR image has a bluish cast on every backbone, which matches the shift between its channels.
PWL produces false colors on every backbone, and its HDR images lose contrast.

\textbf{Observed and held-out exposures.}
In \cref{fig:exp:qual_exposure}, we hold the test viewpoint fixed and vary the exposure.
At $t_3$, PWL closely matches the reference and has the highest PSNR on \textit{box}.
At a held-out exposure, it partially inverts the tones of \textit{box} and renders \textit{flower} almost white.
The MLP, whose curves do not drop in these two scenes, remains accurate at the held-out exposures, where it is $0.8$~dB better than CalCRF on \textit{box} and $0.3$~dB worse on \textit{flower}.
At $t_3$, however, it is $2.6$ and $4.7$~dB worse than CalCRF, which learns its largest exposure offset for this setting (see \cref{fig:app:crf_accuracy} in the Appendix).

\subsection{Ablation Study}
\label{sec:exp:ablation}
We remove one component of CalCRF at a time on 2DTS (\cref{tab:exp:crl_abl}).
The largest losses in synthetic HDR accuracy occur when we remove the exposure projection or white-balance constraint, even though LDR-OE changes by less than $0.5$~dB in both cases.

\textbf{Smoothness.}
Removing the curvature penalty reduces synthetic LDR-OE by only $0.5$~dB, yet lowers LDR-NE by $9.6$~dB and HDR PSNR by $4.7$~dB.
The penalty thus helps constrain the response between observed exposures on synthetic scenes.
On real scenes, removing it raises LDR-OE by $0.2$~dB and LDR-NE by $0.1$~dB on average.

\textbf{Projection of the offsets.}
Without projection, exposure offsets can absorb a global scale and an exponent (\cref{sec:app:offset}).
LDR-OE stays level or improves, yet synthetic HDR PSNR falls by $9.13$~dB.
LDR-NE falls by $12.5$~dB on synthetic scenes and $13.8$~dB on real scenes.

\textbf{White balance (WB).}
Removing the white-balance constraint changes LDR PSNR by at most $0.1$~dB but lowers HDR PSNR by $6.4$~dB.
Aligning each channel separately to ground truth restores HDR PSNR to $38.17$~dB, close to the full model's $38.20$~dB.
This attributes nearly the entire loss to a color cast in the recovered scene.

\textbf{Exposure offsets and per-channel curves.}
On real scenes, removing the offsets lowers LDR-OE and LDR-NE by $0.8$ and $0.5$~dB, respectively.
Sharing one curve across channels lowers them by $0.9$ and $0.7$~dB.
Both changes affect the synthetic results by at most $0.1$~dB, consistent with the exact exposure times and shared response used to generate these images.
We use the same model for both datasets.

\begin{table}[tb]
    \centering
    \caption{Ablation of CalCRF and the learned exposure offsets with the 2DTS backbone. We report PSNR averaged over all scenes. W/o smoothness: $\lambda_s=0$; shared curve: one curve for all color channels; w/o projection: $Q=I$ in \cref{eq:offset}; w/o WB: no white-balance reparameterization (\cref{eq:wb}); w/o offsets: no learned exposure offsets. \textbf{Bold} and \underline{underlined} indicate the best and second-best results in each column.}
    \resizebox{\linewidth}{!}{
    \begin{tabular}{l|ccc|cc}
    \toprule
    \multirow{2.5}{*}{CRF} & \multicolumn{3}{c|}{Synthetic} & \multicolumn{2}{c}{Real} \\
    \cmidrule(lr){2-4} \cmidrule(lr){5-6}
    & LDR-OE & LDR-NE & HDR & LDR-OE & LDR-NE \\
    \midrule
    w/o smoothness & 38.76 & 29.34 & 33.49 & \textbf{35.09} & \textbf{33.67} \\
    w/o projection & \textbf{39.76} & 26.44 & 29.07 & 34.96 & 19.80 \\
    w/o WB & 39.24 & 38.85 & 31.77 & \underline{34.89} & 33.54 \\
    w/o offsets & 39.18 & 38.83 & 38.13 & 34.12 & 33.07 \\
    shared curve & \underline{39.33} & \textbf{38.98} & \textbf{38.26} & 33.96 & 32.91 \\
    \midrule
    \textbf{CalCRF (full)} & 39.30 & \underline{38.95} & \underline{38.20} & \underline{34.89} & \underline{33.57} \\
    \bottomrule
    \end{tabular}}
    \label{tab:exp:crl_abl}
\end{table}

\subsection{Measured Camera Responses}
\label{sec:exp:measured}
To test whether the findings extend beyond the single analytic CRF used for the synthetic scenes, we regenerate the LDR images with three measured RGB responses from DoRF~\citep{grossberg2004modeling}.
We use Kodachrome-64 (A), Portra-400VC (B), and Ektachrome-64 (C).
A fourth set, B$+\Delta t$, adds exposure errors to B, including a $22\%$ increase over the nominal $t_3$ (\cref{sec:app:measured}).

\begin{table}[t]
\centering
\caption{Measured camera responses on the synthetic scenes (PSNR, 3DGS, pixel level). HDR (ch.) aligns each channel by its own scale, which removes any color cast. Error: curve RMSE in 8-bit code values. Calib.: our white balance and offsets.}
\label{tab:exp:measured}
\resizebox{\linewidth}{!}{
\begin{tabular}{llccccc}
\toprule
Set & CRF & LDR-OE & LDR-NE & HDR & HDR (ch.) & Error \\
\midrule
\multirow{3}{*}{A} & MLP & \textbf{34.97} & 28.03 & 29.85 & 36.29 & 12.72 \\
 & Monotone MLP + calib. & 34.79 & 28.77 & \textbf{36.65} & \textbf{36.76} & 2.41 \\
 & CalCRF & 34.47 & \textbf{30.01} & 36.59 & 36.58 & \textbf{1.62} \\
\midrule
\multirow{3}{*}{B} & MLP & \textbf{40.20} & 33.49 & 31.32 & \textbf{38.10} & 9.25 \\
 & Monotone MLP + calib. & 39.97 & 30.77 & 36.71 & 36.97 & 3.11 \\
 & CalCRF & 39.11 & \textbf{34.81} & \textbf{37.01} & 37.92 & \textbf{2.89} \\
\midrule
\multirow{3}{*}{C} & MLP & \textbf{34.84} & 27.92 & 30.41 & 36.32 & 11.76 \\
 & Monotone MLP + calib. & 34.70 & 28.26 & \textbf{32.26} & 36.48 & \textbf{8.11} \\
 & CalCRF & 34.43 & \textbf{30.14} & 31.68 & \textbf{36.68} & 8.40 \\
\midrule
\multirow{4}{*}{B$+\Delta t$} & MLP & 36.85 & 29.86 & 30.79 & 36.49 & 9.70 \\
 & Monotone MLP + calib. & \textbf{39.72} & 31.75 & \textbf{37.63} & \textbf{38.12} & \textbf{2.59} \\
 & CalCRF & 38.87 & \textbf{33.56} & 37.11 & 38.03 & 2.84 \\
 & CalCRF w/o offsets & 36.47 & 31.01 & 35.65 & 36.50 & 3.50 \\
\bottomrule
\end{tabular}}
\vspace{-1em}
\end{table}

CalCRF improves HDR PSNR over the MLP by $1.3$ to $6.7$~dB across the four sets (\cref{tab:exp:measured}).
On A, B, and C, correcting a color cast accounts for most of the gain, even though LDR-OE falls by $0.4$ to $1.1$~dB.
The HDR gain is smallest on C, which violates the middle-gray assumption in \cref{eq:wb}.
On B$+\Delta t$, CalCRF recovers $0.18$ to $0.20$~EV of the identifiable $0.19$~EV error at $t_3$.
The calibrated monotone MLP is within $0.6$~dB of CalCRF on HDR.
CalCRF achieves the highest LDR-NE on every set, exceeding the MLP by $1.3$ to $3.7$~dB and the calibrated monotone MLP by $1.2$ to $4.0$~dB.

\subsection{Training with a Known Camera Response}
\label{sec:exp:truecrf}
We train 3DGS and 2DTS on synthetic scenes with the true CRF $f^\star$ applied after compositing (\cref{tab:exp:truecrf}).

\begin{table}[t]
\centering
\caption{Learned and known responses on synthetic scenes (PSNR in dB, pixel level). We vary the radiance scale for the true CRF. CalCRF learns both the curve and its scale.}
\label{tab:exp:truecrf}
\setlength{\tabcolsep}{3pt}
\resizebox{\linewidth}{!}{
\begin{tabular}{llcccccc}
\toprule
\multirow{2.5}{*}{CRF} & \multirow{2.5}{*}{Radiance scale} & \multicolumn{3}{c}{3DGS} & \multicolumn{3}{c}{2DTS} \\
\cmidrule(lr){3-5} \cmidrule(lr){6-8}
 & & OE & NE & HDR & OE & NE & HDR \\
\midrule
\multirow{3}{*}{True CRF} & None ($s=0$) & 32.96 & 32.30 & 32.46 & 33.00 & 32.33 & 32.77 \\
 & Fixed, $f(0)=0.5$ & 38.58 & 38.17 & 37.15 & 36.50 & 36.02 & 35.85 \\
 & Per scene & 41.93 & 41.66 & \textbf{39.90} & 39.08 & 38.71 & \textbf{38.20} \\
\midrule
CalCRF & Learned & \textbf{42.12} & \textbf{41.79} & 39.86 & \textbf{39.30} & \textbf{38.95} & \textbf{38.20} \\
\bottomrule
\end{tabular}}
\vspace{-3em}
\end{table}

\textbf{Radiance scale.}
Shifting the response to $f(x)=f^\star(x+s)$ and scaling radiance by $e^{-s}$ preserves every LDR prediction (\cref{sec:app:evaluation}).
Choosing $s$ so that $f(0)=0.5$ improves all three metrics on both backbones.
The best results with the true CRF come from estimating $s$ per scene so that a uniform scene of unit radiance best matches the mean intensities of the training images.

\textbf{Learned response.}
CalCRF can shift its curve along the log-exposure axis during training.
On 3DGS, it reaches $39.86$~dB in HDR PSNR, compared with $39.90$~dB for the true CRF with a per-scene scale.
On 2DTS, both reach $38.20$~dB.
Across all three metrics and both backbones, the difference is below $0.3$~dB on average and within $1.0$~dB on every scene.
\cref{sec:app:nerf} examines the corresponding comparison on NeRF.

\section{Conclusion}
\label{sec:conclusion}
The choice of camera response affects the radiance recovered during HDR 3D reconstruction.
Across four 3D representations, models with similar LDR accuracy at observed exposures can recover different response curves and markedly different scene colors.
CalCRF applies a monotone response after radiance compositing, aligns the channels at middle gray, and constrains exposure corrections.
It improves HDR performance on all backbones in our controlled study.
In our main novel view synthesis evaluation, the median per-scene drop in LDR PSNR from observed to held-out exposures is $0.7$~dB for CalCRF, $1.7$~dB for the MLP, and $17.7$~dB for PWL.
The corresponding maximum drops are $5.4$, $29.7$, and $29.9$~dB.
These findings motivate evaluating HDR reconstructions alongside the recovered response curves, even when the model reproduces the observed exposures accurately.
We hope this work will inspire future HDR methods to reconstruct HDR scenes from multi-exposure LDR images in a physically plausible way.

\section*{AI Use Statement}
We used Claude (Anthropic) to write experiment and plotting code, to run experiments, and to help analyze the results. All AI-assisted work was reviewed, and we take full responsibility for the content of this manuscript.

\section*{Impact Statement}

This paper presents work whose goal is to advance the field of Machine
Learning. There are many potential societal consequences of our work, none
which we feel must be specifically highlighted here.

\bibliography{example_paper}
\bibliographystyle{icml2027}

\newpage
\appendix
\crefalias{section}{appendix}
\crefalias{subsection}{appendix}
\onecolumn
\renewcommand{\topfraction}{0.95}
\renewcommand{\bottomfraction}{0.7}
\renewcommand{\floatpagefraction}{0.85}
\setcounter{topnumber}{4}
\setcounter{totalnumber}{6}
\setlength{\textfloatsep}{12pt plus 2pt minus 3pt}
\setlength{\floatsep}{10pt plus 2pt minus 2pt}
\setlength{\intextsep}{10pt plus 2pt minus 2pt}
\makeatletter
\setlength{\@fptop}{0pt}
\makeatother
\section{Implementation Details}
\label{sec:app:implementation}

\subsection{Training Configuration}
Following HDR-NeRF \citep{hdrnerf} and GaussHDR \citep{gausshdr}, images in the synthetic and real datasets are 2$\times$ and 4$\times$ downsampled to save training memory, respectively. The CRF uses $K=24$ knots on $[-10,6]$ in $\ln(H\Delta t)$, about 23 stops, and $\ln H$ is computed as $\ln(H+10^{-6})$.
Our models are trained on a single NVIDIA RTX 3090 with 24~GB of memory. The loss in \cref{eq:loss} uses $\lambda_s=10^{-4}$ and $\lambda_b=0.1$. For 3DGS \citep{3dgs} and 2DTS \citep{2dts}, the image loss in $\mathcal{L}_{\mathrm{backbone}}$ is $(1-\lambda_{\mathrm{D}})\,\mathcal{L}_1+\lambda_{\mathrm{D}}\,\mathcal{L}_{\mathrm{D\text{-}SSIM}}$ with $\lambda_{\mathrm{D}}=0.2$. NeRF \citep{nerf} and Voxel \citep{plenoxels} use the mean squared error of their original implementations, and both $\lambda_s$ and $\lambda_b$ are multiplied by $0.02$ to match its scale. The CRF parameters and the setting errors $a_k$ are optimized with Adam at a learning rate that decays exponentially from $5\times10^{-3}$ to $5\times10^{-4}$, and the shot-to-shot errors $b_i$ from $5\times10^{-4}$ to $5\times10^{-5}$.

\subsection{CRF Evaluation and Initialization}
\label{sec:app:crf_impl}

Below the first knot, $\ell$ is linear with slope $s_{\mathrm{lo}}$, so the dark end is a power law, $F\propto(H\Delta t)^{s_{\mathrm{lo}}}$. Above the last knot, its slope is $-s_{\mathrm{hi}}$, so the bright end approaches the finite asymptote $F(\infty)=F(t_K)+e^{\ell_K}/s_{\mathrm{hi}}$.
On each segment the integral has the closed form $\int_0^{d} e^{\ell_j+\sigma_j s}\,\mathrm{d}s = e^{\ell_j}(e^{\sigma_j d}-1)/\sigma_j$ with $\sigma_j=(\ell_{j+1}-\ell_j)/h$, so $f$ is evaluated exactly, without numerical quadrature.

\textbf{Saturation.}
The asymptote $F(\infty)$ is learned. If it exceeds $1$, the curve reaches $1$ at a finite exposure and stays there, as a saturated sensor does; otherwise it approaches its asymptote smoothly. At the pixel level, the clip in \cref{eq:method:our_crf} passes the gradient above $1$ only if it asks for a smaller output. A pixel that is predicted beyond saturation but is not saturated in the image is thus still pulled back, while a saturated pixel, whose output cannot change, is never pushed further up.
The CRF is therefore strictly increasing below saturation and constant above it. It maps darkness to zero and never decreases, as required in \cref{sec:methods:pre_crf}; the exposure at which it saturates is learned rather than fixed, because the scale of the radiance is unknown.

\textbf{Initialization and regularization.}
We initialize $\ell$ to a constant, \textit{i.e.}, equal output increments per stop over the knot range, with $s_{\mathrm{lo}}=s_{\mathrm{hi}}=1$ and $F(\infty)=1$; synthetic and real scenes use the same initialization.
The penalty in \cref{eq:smooth} approximates $\int \ell''(s)^2\,\mathrm{d}s$ and therefore does not depend on the knot spacing. Its zero-cost curves are those with a linear $\ell$, \textit{i.e.}, logarithmic and power-law responses; the curve that renders the synthetic scenes is not among them.

\textbf{White-balance solver.}
Since $g_c$ is monotone, $m_c$ is unique; we find it by a grid search followed by one Newton step, which also carries the implicit-function gradient $\partial m_c/\partial\theta=-(\partial g_c/\partial\theta)/g_c'(m_c)$ with respect to the curve parameters $\theta$.
The reparameterization removes only the two relative degrees of freedom of the channels and uses no knowledge of the true CRF.

\subsection{Ambiguities in Exposure Calibration}
\label{sec:app:offset}

The projection $Q$ in \cref{eq:offset} removes the two components that LDR images cannot determine.
A constant offset is equivalent to a global scale of $H$.
An offset linear in the log exposure time, $\delta_i=(\beta-1)\ln\Delta t_i$, is equivalent to the radiance $H^{1/\beta}$ with the stretched curve $f(\beta x)$ and no offset: the LDR images are identical, but the HDR image is not.
This is the exponent ambiguity of radiometric calibration, which known exposure times resolve~\cite{debevec1997}.
The nominal times thus fix the scale and the ratios of the exposures, and the offsets only correct deviations from them; with three exposure settings, one degree of freedom remains for the setting errors.

\subsection{Evaluation Protocol}
\label{sec:app:evaluation}

The pairs $(H,f_c)$ and $(\kappa H,f_c(\cdot-\ln\kappa))$ produce identical LDR images, so the absolute radiance scale is undetermined.
For each synthetic test view, we scale the predicted HDR image by the median ratio of ground truth to prediction, using a single factor across channels.
We divide both images by the maximum ground-truth value and apply $\mu$-law tone mapping ($\mu=5000$) before computing image metrics.
For CRF evaluation, we estimate one radiance scale per synthetic scene from the training views.
We use it to shift the log-exposure axis equally for all three channels and compare the learned RGB responses with the known CRF over the sampled training range (\cref{fig:app:crf_accuracy}(a)).

\subsection{Adapting PWL to Known Exposure Times}
\label{sec:app:pwl}

We keep the curve of the released HDR-Plenoxels code \citep{hdr-plenoxels}: $257$ uniform knots on $[0,1]$ with fixed end points, the initialization $u^{1/2.2}$, the second-difference penalty, and the leaky thresholding above $u=1$.
The original learns a CRF and a white balance for every training image, which are not defined for held-out exposures.
We replace them with one curve per channel and scene, evaluated at $u=H\Delta t/\Delta t_{\mathrm{ref}}$, where $\Delta t_{\mathrm{ref}}$ is the geometric mean of the training exposure times.
We convert the released penalty weight to our value range and image losses, which gives $4\times10^{-3}$ for NeRF and Voxel and $0.2$ for 3DGS and 2DTS, without tuning.
The curve is optimized with Adam at a learning rate that decays exponentially from $5\times10^{-3}$ to $5\times10^{-4}$, as for CalCRF.

\section{Radiance Scale and Training with the True CRF}
\label{sec:app:scale_truecrf}

\subsection{Why NeRF Benefits Less from CalCRF}
\label{sec:app:nerf}

\textbf{The radiance field is the bottleneck.}
On the synthetic scenes, we exchange the learned radiance and the learned response with their ground truth, using the saved 8-bit test renderings at the pixel level and one global scale per scene. The MLP in this exchange is the variant with the unit-exposure loss of HDR-NeRF.
With the true CRF, the radiance learned with the MLP reaches $39.06$~dB on LDR-OE and that learned with CalCRF $38.63$~dB, close to the $39.18$ and $38.65$~dB of the actual renderings.
With the true radiance, the learned MLP and CalCRF responses reach $42.36$ and $42.61$~dB, as the true CRF does ($42.48$~dB).
The true CRF is limited by the image resolution: the reference radiance is downsampled before the CRF, but the LDR images after it.
Both learned responses are therefore accurate enough, CalCRF slightly more so, and the remaining error lies in the radiance field.

\begin{wraptable}{r}{0.5\textwidth}
\centering
\small
\caption{NeRF with learned and true responses on the synthetic scenes (PSNR, pixel level). The true CRF serves as a reference.}
\label{tab:app:oracle}
\begin{tabular}{lccc}
\toprule
CRF & LDR-OE & LDR-NE & HDR \\
\midrule
MLP & 39.20 & 38.14 & 32.93 \\
MLP, unit-exposure loss & \textbf{39.26} & 38.15 & 37.96 \\
CalCRF & 38.72 & 38.04 & 37.69 \\
CalCRF, $f_c(0)=0.5$ & 39.03 & 38.32 & 37.90 \\
True CRF & 39.15 & \textbf{38.54} & \textbf{38.08} \\
\bottomrule
\end{tabular}
\end{wraptable}
\textbf{Training with the true CRF hardly improves the LDR rendering.}
We also train NeRF on the synthetic scenes with the response fixed to the true CRF, shifted so that $f(0)=0.5$ (\cref{tab:app:oracle}).
Knowing the response exactly gives no gain over the MLP on LDR-OE ($-0.05$~dB) and a gain of $0.40$~dB on LDR-NE.
A better CRF alone can thus hardly improve the LDR rendering of the MLP here.
HDR is different: the true CRF is $5.15$~dB better than the MLP, but only $0.12$~dB better than the MLP with the unit-exposure loss, which fixes the scale of every channel.
Without this loss, the HDR error of the MLP is mostly a color cast; if each channel is aligned by its own scale, it reaches $37.94$~dB.
CalCRF is $0.43$~dB below the true CRF on LDR-OE, although its curves are accurate. Fixing its radiance scale (\cref{sec:app:scale}) reduces this to $0.12$~dB, so most of its deficit on NeRF comes from the free scale and not from the shape of the curve.

\subsection{Fixing the Radiance Scale}
\label{sec:app:scale}

\cref{eq:wb} fixes the relative scales of the channels but leaves the common scale of $H$ free, and the MLP in our main comparison leaves the scale of every channel free.
Here we fix the scale for both (\cref{tab:app:scale}).
For the MLP, we add the unit-exposure loss of HDR-NeRF, which pulls $f_c(0)$ towards a target value in every channel.
For CalCRF, we replace the shift $m_c-\bar m$ in \cref{eq:wb} so that $f_c(0)$ equals the target exactly.
We use the target $0.5$ for all scenes, the value that HDR-NeRF uses for real scenes.
For the synthetic scenes, HDR-NeRF uses $0.73$, which is the value of the true CRF at unit exposure ($0.5^{1/2.2}$). We do not use it, because our protocol assumes no knowledge of the CRF.

\begin{table}[!htbp]
\centering
\small
\caption{MLP and CalCRF with a free and a fixed radiance scale (PSNR, pixel level). The unit-exposure loss and the fixed scale use the target $0.5$ for all scenes.}
\label{tab:app:scale}
\begin{tabular}{llccccc}
\toprule
\multirow{2.5}{*}{Backbone} & \multirow{2.5}{*}{CRF} & \multicolumn{3}{c}{Synthetic} & \multicolumn{2}{c}{Real} \\
\cmidrule(lr){3-5} \cmidrule(lr){6-7}
 & & LDR-OE & LDR-NE & HDR & LDR-OE & LDR-NE \\
\midrule
\multirow{4}{*}{NeRF} & MLP & 39.20 & 38.14 & 32.93 & 33.89 & 32.79 \\
 & MLP, unit-exposure loss & \textbf{39.26} & 38.15 & \textbf{37.96} & 33.93 & 32.85 \\
 & CalCRF & 38.72 & 38.04 & 37.69 & \textbf{34.64} & \textbf{33.06} \\
 & CalCRF, fixed scale & 39.03 & \textbf{38.32} & 37.90 & 34.57 & 32.98 \\
\midrule
\multirow{4}{*}{Voxel} & MLP & \textbf{35.19} & 30.67 & 29.10 & 30.28 & 29.56 \\
 & MLP, unit-exposure loss & 31.04 & 19.77 & 24.97 & 29.33 & 28.37 \\
 & CalCRF & 34.80 & \textbf{34.06} & \textbf{34.83} & \textbf{30.63} & \textbf{29.95} \\
 & CalCRF, fixed scale & 33.40 & 33.24 & 33.62 & 25.80 & 25.38 \\
\midrule
\multirow{4}{*}{3DGS} & MLP & \textbf{42.24} & 40.61 & 31.20 & 34.65 & 33.65 \\
 & MLP, unit-exposure loss & 38.52 & 33.02 & 33.64 & 33.23 & 30.61 \\
 & CalCRF & 42.12 & \textbf{41.79} & \textbf{39.86} & \textbf{35.08} & \textbf{33.68} \\
 & CalCRF, fixed scale & 40.56 & 40.19 & 38.83 & 32.09 & 31.73 \\
\midrule
\multirow{4}{*}{2DTS} & MLP & 38.93 & 34.80 & 30.64 & 34.28 & 33.38 \\
 & MLP, unit-exposure loss & 35.28 & 25.32 & 27.41 & 31.98 & 28.36 \\
 & CalCRF & \textbf{39.30} & \textbf{38.95} & \textbf{38.20} & \textbf{34.89} & \textbf{33.57} \\
 & CalCRF, fixed scale & 37.18 & 35.94 & 35.79 & 31.34 & 31.10 \\
\bottomrule
\end{tabular}
\end{table}

\textbf{With the target $0.5$, the unit-exposure loss works well only on NeRF.}
On NeRF, the loss raises the HDR PSNR of the MLP by about $5$~dB at both placements and changes the LDR means by at most $0.1$~dB.
On the other backbones, it lowers the synthetic LDR-NE by $5.7$ to $10.9$~dB over both placements, although it raises the HDR PSNR on 3DGS at the pixel level by $2.4$~dB.
We therefore use the MLP without this loss in the main comparison, which gives it a higher LDR-NE on these three backbones but a lower HDR PSNR on NeRF and on pixel-level 3DGS.
The model can satisfy the loss in two ways: by scaling the radiance so that a smooth curve passes through the given point, or by bending the curve locally.
A plausible reason for the difference is that NeRF \citep{nerf} can rescale the radiance of the whole scene through its shared network weights, while voxels, Gaussians, and triangles store radiance locally.

\textbf{CalCRF with a fixed scale.}
On NeRF, fixing the scale raises the synthetic means by $0.2$ to $0.3$~dB at the pixel level.
On the other backbones, it lowers every pixel-level mean, by $0.8$ to $3.0$~dB on the synthetic scenes and by $1.9$ to $4.8$~dB on the real scenes.
The primitive level behaves similarly, and with 2DTS the synthetic LDR-OE rises by $0.8$~dB while HDR falls by $1.2$~dB.
We therefore leave the common scale free in CalCRF on all backbones.

\section{Additional Baselines}
\label{sec:app:more_baselines}

\subsection{Released Code of the Baselines}
\label{sec:app:baselines}

We also run the original methods on our split and score them with the same metrics (\cref{tab:app:baselines}).
HDR-NeRF \citep{hdrnerf} uses its released code and settings, including its unit-exposure loss.
HDR-Plenoxels \citep{hdr-plenoxels} uses its released code with one CRF per scene and the known exposure times, because its per-image CRFs are not defined for held-out exposures.
HDR-GS \citep{hdr-gs} uses its released code with the official exposure times without HDR supervision on the synthetic scenes.

\begin{wraptable}[9]{r}{0.58\textwidth}
\vspace{-4pt}
\centering
\small
\setlength{\tabcolsep}{3pt}
\caption{Original methods on our split (PSNR). HDR supervision is available only for the synthetic scenes.}
\label{tab:app:baselines}
\begin{tabular}{lccccc}
\toprule
\multirow{2.5}{*}{Method} & \multicolumn{3}{c}{Synthetic} & \multicolumn{2}{c}{Real} \\
\cmidrule(lr){2-4} \cmidrule(lr){5-6}
 & LDR-OE & LDR-NE & HDR & LDR-OE & LDR-NE \\
\midrule
HDR-NeRF & 39.48 & 38.59 & 38.07 & 34.70 & 32.56 \\
HDR-Plenoxels (adapted) & 25.60 & 21.82 & 24.21 & 26.23 & 5.21 \\
HDR-GS (w/o HDR sup.) & 40.96 & 25.35 & 24.15 & 36.16 & 31.80 \\
\bottomrule
\end{tabular}
\end{wraptable}
The HDR-Plenoxels row is not expected to match pixel-level PWL on Voxel in \cref{tab:exp:syn_psnr,tab:exp:real_psnr}: the radiance activation, the background, and the optimization of the CRF differ.
In both implementations, the curve can decrease between the training exposures, and making the released curve monotone, with no other change, raises LDR-NE from $21.82$ to $24.49$~dB on the synthetic scenes and from $5.21$ to $30.35$~dB on the real ones.

\subsection{Smooth Activation for the MLP}
\label{sec:app:softplus}

The MLP of HDR-NeRF and HDR-GS uses ReLU, whose output can bend sharply between the training exposures.
\cref{tab:app:softplus} replaces ReLU by Softplus on 3DGS.

\begin{table}[!htbp]
\centering
\small
\caption{MLP with a smooth activation on 3DGS (PSNR).}
\label{tab:app:softplus}
\begin{tabular}{llccccc}
\toprule
\multirow{2.5}{*}{Placement} & \multirow{2.5}{*}{CRF} & \multicolumn{3}{c}{Synthetic} & \multicolumn{2}{c}{Real} \\
\cmidrule(lr){3-5} \cmidrule(lr){6-7}
 & & LDR-OE & LDR-NE & HDR & LDR-OE & LDR-NE \\
\midrule
\multirow{3}{*}{Primitive} & MLP (ReLU) & 43.13 & 35.21 & 30.26 &  \textbf{36.22} & 32.83 \\
 & MLP (Softplus) & \textbf{43.23} & \textbf{42.60} & 30.56 & 35.75 & 32.22 \\
 & CalCRF & 43.18 & 42.53 & \textbf{37.59} & 35.98 & \textbf{33.32} \\
\midrule
\multirow{3}{*}{Pixel} & MLP (ReLU) & \textbf{42.24} & 40.61 & 31.20 & 34.65 & 33.65 \\
 & MLP (Softplus) & 42.19 & \textbf{41.84} & 31.26 & 34.27 & 32.86 \\
 & CalCRF & 42.12 & 41.79 & \textbf{39.86} & \textbf{35.08} & \textbf{33.68} \\
\bottomrule
\end{tabular}
\end{table}

\textbf{Held-out exposures.}
On the synthetic scenes, the Softplus MLP improves the performance of the ReLU MLP at LDR-NE, by $7.39$~dB at the primitive level and by $1.23$~dB at the pixel level.

\textbf{HDR.}
Softplus does not improve HDR, where CalCRF is $8.6$~dB (pixel) and $7.0$~dB (primitive) better.
This gap is a color cast: with a separate scale for each channel, the two differ by only about $0.1$~dB or less.

\textbf{Real scenes.}
Here Softplus gives the lowest PSNR of the three CRFs at both placements.
CalCRF is $0.8$ and $1.1$~dB better on LDR-NE and $0.8$ and $0.2$~dB better on LDR-OE at the pixel and the primitive level, respectively.

\subsection{Strengthened Baselines}
\label{sec:app:strong}

CalCRF combines a monotone spline with a white-balance gauge and exposure offsets.
To separate the spline from the other components, we give the same gauge and offsets to a monotone MLP and to a monotone PWL (\cref{tab:app:strong}).
The monotone MLP has positive weights, and the monotone PWL keeps the released smoothness penalty.

\begin{table}[tbp]
\centering
\small
\caption{Strengthened baselines with pixel-level placement (PSNR). Curve error is the RMSE to the true CRF in 8-bit code values, averaged over the synthetic scenes. Our calibration denotes the white-balance gauge and the exposure offsets of CalCRF.}
\label{tab:app:strong}
\begin{tabular}{llcccccc}
\toprule
\multirow{2.5}{*}{Backbone} & \multirow{2.5}{*}{CRF} & \multicolumn{4}{c}{Synthetic} & \multicolumn{2}{c}{Real} \\
\cmidrule(lr){3-6} \cmidrule(lr){7-8}
 & & LDR-OE & LDR-NE & HDR & Curve error & LDR-OE & LDR-NE \\
\midrule
\multirow{4}{*}{3DGS} & MLP & 42.24 & 40.61 & 31.20 & 7.09 & 34.65 & 33.65 \\
 & Monotone PWL + our calibration & 28.46 & 21.29 & 24.57 & 16.41 & 31.80 & 29.07 \\
 & Monotone MLP + our calibration & \textbf{42.25} & 40.44 & 39.80 & 0.66 & \textbf{35.30} & \textbf{34.10} \\
 & CalCRF & 42.12 & \textbf{41.79} & \textbf{39.86} & \textbf{0.32} & 35.08 & 33.68 \\
\midrule
\multirow{4}{*}{2DTS} & MLP & 38.93 & 34.80 & 30.64 & 7.72 & 34.28 & 33.38 \\
 & Monotone PWL + our calibration & 28.98 & 20.71 & 25.57 & 16.15 & 30.04 & 26.12 \\
 & Monotone MLP + our calibration & 39.21 & 37.20 & 37.73 & 1.03 & \textbf{34.99} & \textbf{33.84} \\
 & CalCRF & \textbf{39.30} & \textbf{38.95} & \textbf{38.20} & \textbf{0.33} & 34.89 & 33.57 \\
\bottomrule
\end{tabular}
\end{table}

With the same constraints, the monotone MLP comes close to CalCRF.
On the synthetic scenes, CalCRF has a higher LDR-NE ($+1.35$~dB on 3DGS and $+1.75$~dB on 2DTS) and at most half the curve error.
On the real scenes, the monotone MLP has a higher average LDR-NE ($+0.42$~dB on 3DGS and $+0.27$~dB on 2DTS).
The other differences are below $0.5$~dB.
The spline is therefore not better in every setting.
On 3DGS, compared with the MLP, the constraints mainly improve HDR ($31.20$ to $39.80$~dB) and the curve error; they do not raise LDR-NE on the synthetic scenes ($40.61$ to $40.44$~dB).
On 2DTS, where this MLP loses on average $9.4$ and $12.7$~dB from LDR-OE to LDR-NE on \textit{chair} and \textit{diningroom}, they also raise LDR-NE ($34.80$ to $37.20$~dB).

Monotonicity alone does not repair PWL on the synthetic scenes.
Even when we fit it directly to the true CRF, without any rendering, an error of about $7$ code values remains, with or without the monotone constraint.

\subsection{Comparison with a Complete System}
\label{sec:app:gausshdr}

\begin{wraptable}[8]{r}{0.535\textwidth}
\vspace{-\intextsep}
\centering
\small
\setlength{\tabcolsep}{3pt}
\caption{CalCRF (pixel level) and GaussHDR on the same 3DGS backbone (PSNR).}
\label{tab:app:gausshdr}
\begin{tabular}{lccccc}
\toprule
\multirow{2.5}{*}{Method} & \multicolumn{3}{c}{Synthetic} & \multicolumn{2}{c}{Real} \\
\cmidrule(lr){2-4} \cmidrule(lr){5-6}
 & LDR-OE & LDR-NE & HDR & LDR-OE & LDR-NE \\
\midrule
CalCRF & 42.12 & 41.79 & 39.86 & 35.08 & 33.68 \\
GaussHDR (3DGS) & \textbf{42.96} & \textbf{42.31} & \textbf{40.05} & \textbf{36.95} & \textbf{34.10} \\
\bottomrule
\end{tabular}
\end{wraptable}
Our main comparison does not include the tone mappers of GaussHDR \citep{gausshdr} and PhysHDR-GS \citep{physhdrgs} because they are not CRFs in the sense of \cref{eq:crf}, \textit{i.e.}, functions of exposure alone.
Their output also depends on local features or on the fusion of several branches, so the same exposure can map to different intensities, and there is no single response curve to compare with the true CRF.
They also rely on components of their own scene models, such as local features or an illumination branch.
Transferring them to our four backbones would therefore change the scene representation together with the CRF, which is the confound that our protocol is designed to avoid.

For reference, \cref{tab:app:gausshdr} compares GaussHDR with CalCRF on the same 3DGS backbone.
Only the Scaffold-GS version of GaussHDR is released, so we port its tone mapping to 3DGS.
GaussHDR is $0.8$ and $0.5$~dB better on synthetic LDR-OE and LDR-NE, $1.9$ and $0.4$~dB better on the real scenes, and $0.2$~dB better on HDR.
It uses local features, two tone-mapping branches, and, on the synthetic scenes, a unit-exposure target that equals the value of the true CRF, whereas CalCRF is a single response curve per channel that uses no such value.

\section{Robustness}
\label{sec:app:robustness}

\subsection{Variation Across Random Seeds}
\label{sec:app:seeds}

We repeat the MLP and CalCRF with three seeds, for 3DGS and 2DTS with pixel-level placement (\cref{tab:app:seeds}).
Unless noted otherwise, the other tables report these means.
The standard deviation of every CalCRF average is at most $0.21$~dB.
On 2DTS, the LDR-NE of the MLP depends on the seed: it falls far below LDR-OE on \textit{chair} and \textit{diningroom} for two of the three seeds, but on no scene for the third.
The LDR-NE advantage of CalCRF on the synthetic scenes is therefore between about $1.2$ and $6.4$~dB, depending on the seed of the MLP.
On 3DGS, the MLP shows no such drop for any seed.
Its LDR-OE on the synthetic scenes and its LDR-NE on the real scenes equal those of CalCRF within the seed variation, whereas CalCRF is $1.2$~dB better on synthetic LDR-NE.
CalCRF has a higher shared-scale HDR PSNR than the MLP for every seed, by $8.7$~dB on average on 3DGS and $7.6$~dB on 2DTS.

\begin{table}[tbp]
\centering
\small
\caption{Variation across three random seeds with pixel-level placement (PSNR, mean $\pm$ standard deviation of the scene averages).}
\label{tab:app:seeds}
\begin{tabular}{llccccc}
\toprule
\multirow{2.5}{*}{Backbone} & \multirow{2.5}{*}{CRF} & \multicolumn{3}{c}{Synthetic} & \multicolumn{2}{c}{Real} \\
\cmidrule(lr){3-5} \cmidrule(lr){6-7}
 & & LDR-OE & LDR-NE & HDR & LDR-OE & LDR-NE \\
\midrule
\multirow{2}{*}{3DGS} & MLP & $\mathbf{42.24\pm0.15}$ & $40.61\pm0.48$ & $31.20\pm0.31$ & $34.65\pm0.04$ & $33.65\pm0.05$ \\
 & CalCRF & $42.12\pm0.10$ & $\mathbf{41.79\pm0.08}$ & $\mathbf{39.86\pm0.21}$ & $\mathbf{35.08\pm0.07}$ & $\mathbf{33.68\pm0.07}$ \\
\midrule
\multirow{2}{*}{2DTS} & MLP & $38.93\pm0.23$ & $34.80\pm2.68$ & $30.64\pm0.70$ & $34.28\pm0.01$ & $33.38\pm0.05$ \\
 & CalCRF & $\mathbf{39.30\pm0.04}$ & $\mathbf{38.95\pm0.04}$ & $\mathbf{38.20\pm0.02}$ & $\mathbf{34.89\pm0.03}$ & $\mathbf{33.57\pm0.02}$ \\
\bottomrule
\end{tabular}
\end{table}

\subsection{Sensitivity to Hyperparameters}
\label{sec:app:sensitivity}

We vary the smoothness weight $\lambda_s$ and the number of knots $K$ one at a time, for 3DGS with pixel-level placement.
\cref{tab:app:sensitivity} reports the change relative to the default run.
Within $\lambda_s\in[3\times10^{-5},3\times10^{-4}]$ or $K\in[24,48]$, every average stays within $0.23$~dB of the default. With $K=12$, LDR-NE on the real scenes falls by $0.33$~dB.
Over the full range of $\lambda_s$, the synthetic averages change by at most $0.11$~dB, while the change of LDR-NE on the real scenes falls steadily from $+0.34$ to $-0.47$~dB as $\lambda_s$ grows.
This test uses the test views, so we do not tune on it and keep the default, which was fixed beforehand.

\begin{table}[tbp]
\begin{minipage}[t]{0.475\textwidth}
\centering
\caption{Sensitivity of CalCRF on 3DGS with pixel-level placement: change in PSNR (dB) relative to the default ($\lambda_s=10^{-4}$, $K=24$).}
\label{tab:app:sensitivity}
\resizebox{\linewidth}{!}{
\begin{tabular}{lccccc}
\toprule
\multirow{2.5}{*}{Setting} & \multicolumn{3}{c}{Synthetic} & \multicolumn{2}{c}{Real} \\
\cmidrule(lr){2-4} \cmidrule(lr){5-6}
 & LDR-OE & LDR-NE & HDR & LDR-OE & LDR-NE \\
\midrule
$\lambda_s=10^{-5}$ & $-0.06$ & $-0.09$ & $-0.04$ & $+0.15$ & $+0.34$ \\
$\lambda_s=3\times10^{-5}$ & $-0.03$ & $-0.02$ & $-0.04$ & $+0.10$ & $+0.22$ \\
$\lambda_s=3\times10^{-4}$ & $-0.09$ & $-0.09$ & $-0.11$ & $-0.13$ & $-0.23$ \\
$\lambda_s=10^{-3}$ & $-0.06$ & $-0.08$ & $-0.08$ & $-0.31$ & $-0.47$ \\
$K=12$ & $-0.05$ & $-0.13$ & $-0.10$ & $-0.11$ & $-0.33$ \\
$K=48$ & $-0.09$ & $-0.09$ & $-0.12$ & $+0.09$ & $+0.10$ \\
\bottomrule
\end{tabular}}
\end{minipage}\hfill
\begin{minipage}[t]{0.505\textwidth}
\centering
\caption{Exposure extrapolation on 3DGS with pixel-level placement (PSNR). All methods train on $t_2$, $t_3$, and $t_4$.}
\label{tab:app:extrapolation}
\resizebox{\linewidth}{!}{
\begin{tabular}{lccccc}
\toprule
\multirow{2.5}{*}{CRF} & \multicolumn{3}{c}{Synthetic} & \multicolumn{2}{c}{Real} \\
\cmidrule(lr){2-4} \cmidrule(lr){5-6}
 & $t_1$ & $t_5$ & HDR & $t_1$ & $t_5$ \\
\midrule
MLP & \textbf{46.57} & \textbf{37.83} & 31.59 & \textbf{31.54} & 32.19 \\
Monotone PWL + our calibration & 29.18 & 21.54 & 30.72 & 18.89 & 18.55 \\
Monotone MLP + our calibration & 46.46 & 37.66 & 39.87 & 31.49 & \textbf{32.52} \\
CalCRF & 46.52 & 37.49 & \textbf{39.96} & 31.39 & 32.27 \\
\bottomrule
\end{tabular}}
\end{minipage}
\end{table}

\subsection{Exposure Extrapolation}
\label{sec:app:extrapolation}

The main experiments only interpolate between the training exposures.
Here we train 3DGS with pixel-level placement on $t_2$, $t_3$, and $t_4$, and test at the two outer exposures $t_1$ and $t_5$ (\cref{tab:app:extrapolation}); $t_1$ is the shortest exposure of the synthetic scenes but the longest of the real scenes.
As in \cref{sec:app:strong}, the monotone MLP and the monotone PWL use our white-balance gauge and exposure offsets, whereas the MLP uses neither.
CalCRF, the MLP, and the monotone MLP extrapolate about equally well: their averages differ by at most $0.34$~dB, and CalCRF is not the best in most columns.
The advantage of CalCRF over the MLP is again in the HDR image ($+8.37$~dB).
The monotone PWL loses more than $12$~dB at both exposures.

\subsection{Measured Camera Responses}
\label{sec:app:measured}

This section gives the setup and a further analysis of the experiment in \cref{sec:exp:measured}; the PSNR values are in \cref{tab:exp:measured}.
The responses come from the DoRF database~\citep{grossberg2004modeling}.
We scale the exposure of each scene so that equally many training pixels are too dark and too bright.
In B$+\Delta t$, every training image has a random exposure error of about $3\%$ in addition to the longer exposure $t_3$.

\textbf{Stability.}
These responses saturate in large image regions: between $10\%$ and $29\%$ of the training pixel values are at least $254$, whereas the analytic curve only approaches $1$.
Averaged over the scenes of each set, CalCRF loses $4.3$ to $5.3$~dB from LDR-OE to LDR-NE, the MLP $6.7$ to $7.0$~dB, and the monotone MLP $6.0$ to $9.2$~dB.
Stable training depends on the gradient at saturation (\cref{sec:app:crf_impl}). If the gradient instead passes straight through the clip in both directions, it can keep raising the radiance of saturated pixels: the number of Gaussians grows beyond $10^7$, and every run exceeds $24$~GB of memory.

\textbf{HDR and LDR.}
On A, B, and C, once each channel is aligned separately, the HDR PSNR of the MLP is within $0.4$~dB of that of CalCRF. On B$+\Delta t$, CalCRF remains $1.5$~dB better.
The HDR PSNR of the monotone MLP is higher than that of CalCRF on three of the four sets, so our calibration also benefits another monotone curve.

\textbf{Exposure errors.}
The identifiable part of the true error at $t_3$ is the part that remains after the projection in \cref{eq:offset}.
Without the offsets, LDR-OE on B$+\Delta t$ falls by $2.4$~dB, LDR-NE by $2.6$~dB, and HDR by $1.5$~dB.

\textbf{Limit of the white balance.}
On C, the HDR PSNR of CalCRF is $31.68$~dB, but $36.68$~dB if each channel is aligned separately, close to its $36.58$~dB on A. The remaining error is therefore a color cast.

\section{Additional Results}
\label{sec:app:results}

\cref{tab:exp:syn_ssim,tab:exp:syn_lpips} report the SSIM and LPIPS of all backbones, CRFs, and placements on the synthetic dataset, and \cref{tab:exp:real_ssim_lpips} reports those on the real-world dataset.
Both metrics agree with the PSNR results: against the MLP, CalCRF has the higher HDR SSIM in all eight synthetic settings and the lower HDR LPIPS in seven. The exception is NeRF on the synthetic scenes, where the two are nearly on par: at held-out exposures, the MLP is better by at most $0.003$ in both metrics.

\begin{table}[tbp]
\centering
\caption{SSIM ($\uparrow$) of HDR reconstruction and LDR rendering on the HDR-NeRF synthetic dataset.}
\label{tab:exp:syn_ssim}
\resizebox{\textwidth}{!}{
\begin{tabular}{lcccccccccc}
\toprule
\multirow{2.5}{*}{Backbone} & \multirow{2.5}{*}{Placement} & \multicolumn{3}{c}{MLP} & \multicolumn{3}{c}{PWL} & \multicolumn{3}{c}{CalCRF} \\
\cmidrule(lr){3-5} \cmidrule(lr){6-8} \cmidrule(lr){9-11}
& & LDR-OE & LDR-NE & HDR & LDR-OE & LDR-NE & HDR & LDR-OE & LDR-NE & HDR \\
\midrule
\multirow{2}{*}{NeRF \citep{nerf}} & Primitive & \textbf{0.976} & \textbf{0.975} & 0.960 & 0.947 & 0.524 & 0.655 & 0.975 & 0.974 & \textbf{0.961} \\
& Pixel & \textbf{0.975} & \textbf{0.974} & 0.958 & 0.896 & 0.432 & 0.622 & 0.972 & 0.971 & \textbf{0.968} \\
\midrule
\multirow{2}{*}{Voxel \citep{plenoxels}} & Primitive & \textbf{0.958} & 0.856 & 0.888 & 0.865 & 0.524 & 0.633 & 0.957 & \textbf{0.955} & \textbf{0.943} \\
& Pixel & \textbf{0.960} & 0.928 & 0.924 & 0.772 & 0.514 & 0.693 & 0.958 & \textbf{0.956} & \textbf{0.951} \\
\midrule
\multirow{2}{*}{3DGS \citep{3dgs}} & Primitive & \textbf{0.989} & 0.936 & 0.945 & 0.877 & 0.430 & 0.666 & \textbf{0.989} & \textbf{0.989} & \textbf{0.980} \\
& Pixel & \textbf{0.989} & 0.988 & 0.965 & 0.871 & 0.505 & 0.661 & \textbf{0.989} & \textbf{0.989} & \textbf{0.986} \\
\midrule
\multirow{2}{*}{2DTS \citep{2dts}} & Primitive & \textbf{0.979} & 0.535 & 0.807 & 0.825 & 0.398 & 0.661 & 0.971 & \textbf{0.972} & \textbf{0.965} \\
& Pixel & 0.982 & 0.940 & 0.950 & 0.833 & 0.493 & 0.669 & \textbf{0.983} & \textbf{0.983} & \textbf{0.980} \\
\bottomrule
\end{tabular}}
\end{table}

\begin{table}[tbp]
\centering
\caption{LPIPS ($\downarrow$) of HDR reconstruction and LDR rendering on the HDR-NeRF synthetic dataset.}
\label{tab:exp:syn_lpips}
\resizebox{\textwidth}{!}{
\begin{tabular}{lcccccccccc}
\toprule
\multirow{2.5}{*}{Backbone} & \multirow{2.5}{*}{Placement} & \multicolumn{3}{c}{MLP} & \multicolumn{3}{c}{PWL} & \multicolumn{3}{c}{CalCRF} \\
\cmidrule(lr){3-5} \cmidrule(lr){6-8} \cmidrule(lr){9-11}
& & LDR-OE & LDR-NE & HDR & LDR-OE & LDR-NE & HDR & LDR-OE & LDR-NE & HDR \\
\midrule
\multirow{2}{*}{NeRF \citep{nerf}} & Primitive & \textbf{0.013} & \textbf{0.014} & \textbf{0.031} & 0.040 & 0.280 & 0.258 & \textbf{0.013} & \textbf{0.014} & 0.032 \\
& Pixel & \textbf{0.014} & \textbf{0.015} & 0.031 & 0.098 & 0.359 & 0.343 & 0.017 & 0.018 & \textbf{0.022} \\
\midrule
\multirow{2}{*}{Voxel \citep{plenoxels}} & Primitive & \textbf{0.042} & 0.126 & 0.114 & 0.104 & 0.337 & 0.304 & 0.043 & \textbf{0.045} & \textbf{0.055} \\
& Pixel & \textbf{0.039} & 0.086 & 0.076 & 0.177 & 0.343 & 0.274 & 0.040 & \textbf{0.043} & \textbf{0.046} \\
\midrule
\multirow{2}{*}{3DGS \citep{3dgs}} & Primitive & \textbf{0.005} & 0.072 & 0.043 & 0.157 & 0.442 & 0.286 & \textbf{0.005} & \textbf{0.005} & \textbf{0.013} \\
& Pixel & \textbf{0.005} & 0.007 & 0.027 & 0.153 & 0.347 & 0.286 & \textbf{0.005} & \textbf{0.005} & \textbf{0.009} \\
\midrule
\multirow{2}{*}{2DTS \citep{2dts}} & Primitive & \textbf{0.015} & 0.254 & 0.202 & 0.221 & 0.477 & 0.288 & 0.017 & \textbf{0.017} & \textbf{0.022} \\
& Pixel & \textbf{0.009} & 0.045 & 0.037 & 0.203 & 0.328 & 0.266 & \textbf{0.009} & \textbf{0.008} & \textbf{0.011} \\
\bottomrule
\end{tabular}}
\end{table}

\begin{table}[tbp]
\centering
\caption{SSIM and LPIPS of LDR rendering on the HDR-NeRF real-world dataset.}
\label{tab:exp:real_ssim_lpips}
\resizebox{\textwidth}{!}{
\begin{tabular}{lccccccccccccc}
\toprule
\multirow{3}{*}{Backbone} & \multirow{3}{*}{Placement} & \multicolumn{6}{c}{SSIM $\uparrow$} & \multicolumn{6}{c}{LPIPS $\downarrow$} \\
\cmidrule(lr){3-8} \cmidrule(lr){9-14}
& & \multicolumn{2}{c}{MLP} & \multicolumn{2}{c}{PWL} & \multicolumn{2}{c}{CalCRF} & \multicolumn{2}{c}{MLP} & \multicolumn{2}{c}{PWL} & \multicolumn{2}{c}{CalCRF} \\
\cmidrule(lr){3-4} \cmidrule(lr){5-6} \cmidrule(lr){7-8} \cmidrule(lr){9-10} \cmidrule(lr){11-12} \cmidrule(lr){13-14}
& & LDR-OE & LDR-NE & LDR-OE & LDR-NE & LDR-OE & LDR-NE & LDR-OE & LDR-NE & LDR-OE & LDR-NE & LDR-OE & LDR-NE \\
\midrule
\multirow{2}{*}{NeRF \citep{nerf}} & Primitive & 0.960 & 0.958 & 0.953 & 0.563 & \textbf{0.962} & \textbf{0.960} & 0.027 & 0.030 & 0.035 & 0.303 & \textbf{0.025} & \textbf{0.028} \\
& Pixel & 0.961 & 0.959 & 0.934 & 0.722 & \textbf{0.963} & \textbf{0.961} & 0.027 & 0.030 & 0.068 & 0.221 & \textbf{0.026} & \textbf{0.029} \\
\midrule
\multirow{2}{*}{Voxel \citep{plenoxels}} & Primitive & 0.931 & 0.926 & 0.854 & 0.652 & \textbf{0.934} & \textbf{0.931} & 0.087 & 0.095 & 0.159 & 0.409 & \textbf{0.079} & \textbf{0.082} \\
& Pixel & 0.932 & 0.929 & 0.785 & 0.647 & \textbf{0.937} & \textbf{0.935} & 0.083 & 0.088 & 0.246 & 0.399 & \textbf{0.073} & \textbf{0.077} \\
\midrule
\multirow{2}{*}{3DGS \citep{3dgs}} & Primitive & 0.978 & 0.974 & 0.945 & 0.452 & \textbf{0.979} & \textbf{0.975} & \textbf{0.012} & 0.017 & 0.059 & 0.427 & \textbf{0.012} & \textbf{0.016} \\
& Pixel & \textbf{0.977} & 0.975 & 0.893 & 0.416 & \textbf{0.977} & \textbf{0.976} & \textbf{0.014} & \textbf{0.016} & 0.175 & 0.380 & \textbf{0.014} & \textbf{0.016} \\
\midrule
\multirow{2}{*}{2DTS \citep{2dts}} & Primitive & 0.973 & 0.966 & 0.901 & 0.455 & \textbf{0.974} & \textbf{0.969} & 0.014 & 0.021 & 0.145 & 0.437 & \textbf{0.013} & \textbf{0.018} \\
& Pixel & 0.972 & 0.971 & 0.894 & 0.480 & \textbf{0.974} & \textbf{0.972} & 0.016 & 0.017 & 0.169 & 0.352 & \textbf{0.015} & \textbf{0.016} \\
\bottomrule
\end{tabular}}
\end{table}

\subsection{Accuracy of the Recovered Response}
\label{sec:app:crf_accuracy}
\begin{figure}[tbp]
    \centering
    \includegraphics[width=\linewidth]{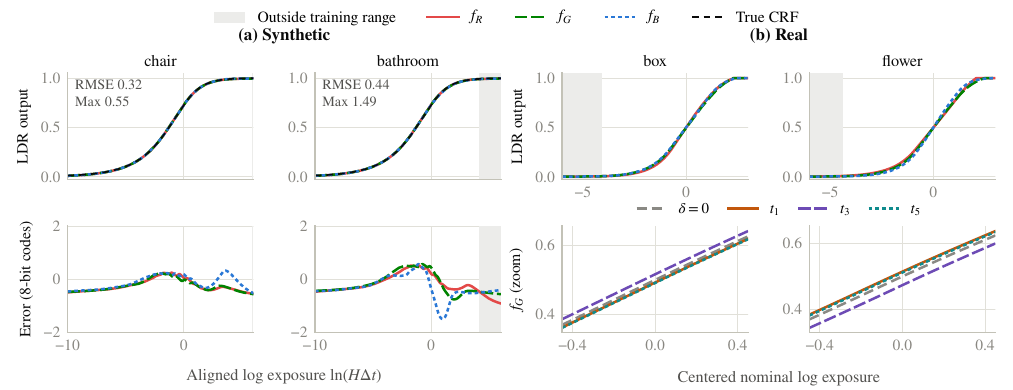}
    \caption{\textbf{Accuracy of the CalCRF response and learned exposure offsets} (2DTS, pixel level).
    (a) Learned and true CRF on two synthetic scenes after alignment by one exposure shift per scene (top), and their difference in 8-bit code values (bottom). \textit{Bathroom} has the largest error of the eight scenes. RMSE and maximum error are computed over the training exposure range.
    (b) Learned curves on two real scenes, centered at the exposure $\bar m$ where all channels reach half intensity (top), and the green curve near this point as a function of the nominal exposure, without an offset ($\delta=0$) and with the offset of each training setting (bottom).}
    \label{fig:app:crf_accuracy}
\end{figure}

\cref{fig:app:crf_accuracy} examines CalCRF with 2DTS \citep{2dts} in more detail.
On the synthetic scenes, the learned and true curves are indistinguishable at full scale, so we also plot their difference.
The RMSE is $0.32$ code values on \textit{chair} and $0.44$ on \textit{bathroom}, where the largest error, $1.49$ code values, occurs in the blue channel.
On the real scenes, whose true response is unknown, the channels coincide at half intensity by construction and differ slightly elsewhere, most visibly on \textit{flower}.
The learned offsets are small: the largest, at $t_3$, is about $0.06$ on \textit{box} and $-0.09$ on \textit{flower} in log exposure, \textit{i.e.}, less than $0.15$ stops.
The offsets of $t_1$ and $t_5$ have the opposite sign because the projection in \cref{eq:offset} removes any constant or linear trend.

\begin{figure}[tbp]
    \centering
    \includegraphics[width=\linewidth]{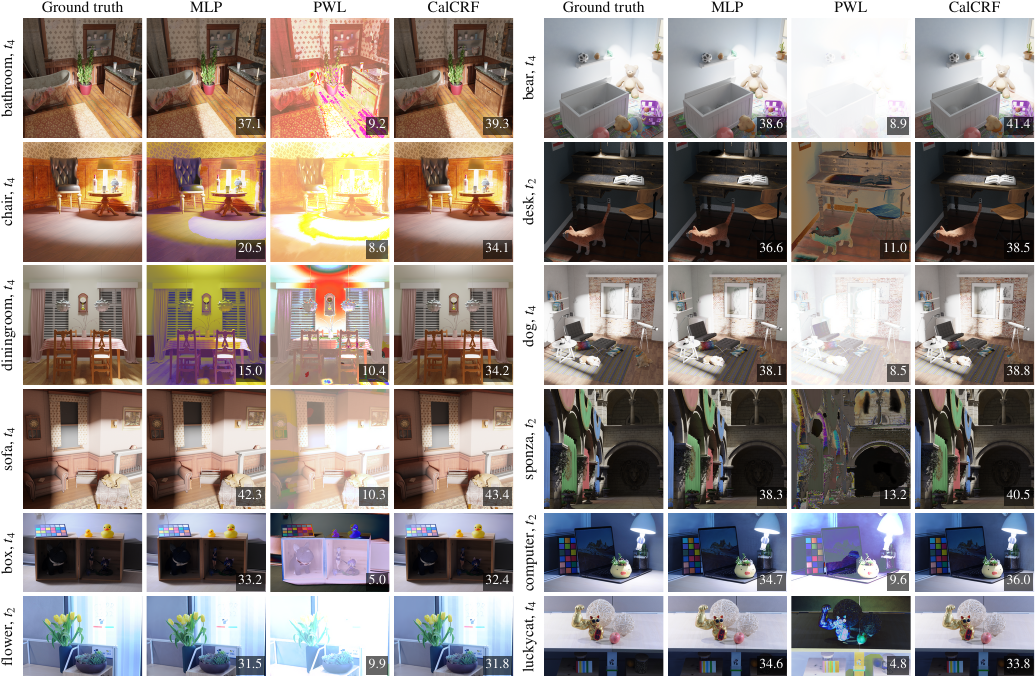}
    \caption{LDR rendering at held-out exposures for all scenes (2DTS, pixel level). Each row shows the held-out test image on which the MLP has its median PSNR for that scene. Numbers are the PSNR of the image shown.}
    \label{fig:app:qual_all}
\end{figure}

\subsection{Qualitative Results}
\begin{figure}[tbp]
    \centering
    \includegraphics[width=\linewidth]{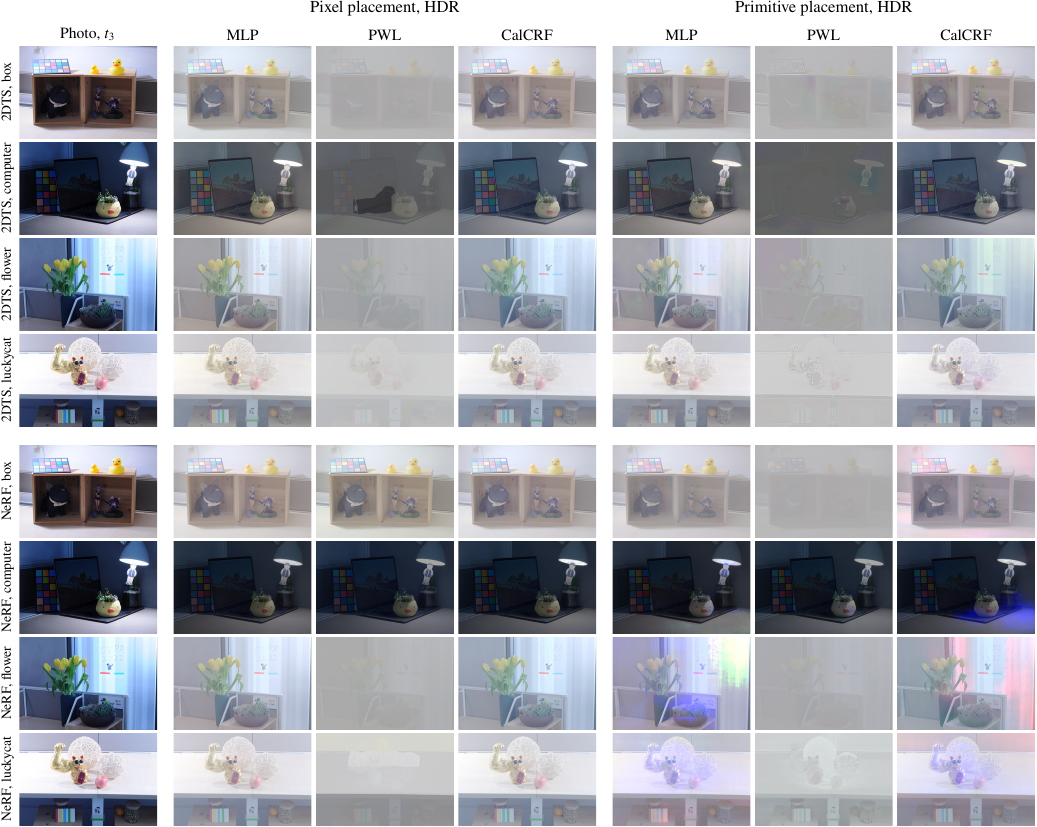}
    \caption{\textbf{HDR images of the real scenes} at both placements ($\mu$-law). Each image is scaled by a single factor that sets its median luminance to a common value, never per channel. The views are those of \cref{fig:app:qual_all}. The photo at $t_3$ is shown for orientation.}
    \label{fig:app:qual_hdr}
\end{figure}

\cref{fig:app:qual_all} compares the CRFs on all twelve scenes at held-out exposures.
\cref{fig:app:qual_hdr} shows a qualitative HDR comparison, for 2DTS and NeRF.
PWL loses most of the contrast on 2DTS and in most images on NeRF.
At the primitive level on NeRF, the MLP and CalCRF both show local false colors, for example on the curtain of \textit{flower}.
A likely reason is that compositing sums the radiance of all samples, including samples whose LDR color is almost black or saturated and hardly constrains their radiance.
These artifacts are absent at the pixel level.

\textbf{Limitations.}
CalCRF assumes a global response per channel and cannot capture spatially varying camera processing and when the channels disagree at middle gray, the reconstructed scene can retain a color cast (\cref{sec:exp:measured}) which we leave for future work.

\end{document}